\pdfoutput=1
\documentclass{article}

\usepackage[main,final]{neurips_2026}

\usepackage[utf8]{inputenc}
\usepackage[T1]{fontenc}
\usepackage{hyperref}
\usepackage{url}
\usepackage{booktabs}
\usepackage{multirow}
\usepackage{bigdelim}
\usepackage{longtable}
\usepackage{amsmath}
\usepackage{amsfonts}
\usepackage{nicefrac}
\usepackage{microtype}
\usepackage{xcolor}
\usepackage{graphicx}
\usepackage{subcaption}
\usepackage{algorithm}
\usepackage{algorithmic}
\usepackage{tikz}
\usetikzlibrary{arrows.meta,positioning,calc,decorations.pathreplacing}
\usetikzlibrary{arrows.meta,calc,positioning}
\usepackage{amsmath,amssymb}

\usepackage{placeins}
\usepackage{pifont}
\usepackage{xspace}
\usepackage{enumitem}

\usepackage{amsmath,amssymb,mathtools,amsthm}
\usepackage[capitalize,noabbrev]{cleveref}
\hypersetup{hidelinks}

\crefname{equation}{Eq.}{Eqs.}
\Crefname{equation}{Equation}{Equations}

\usetikzlibrary{arrows.meta,positioning,fit,calc,decorations.pathreplacing}

\usepackage{wrapfig}

\graphicspath{{plots/}{.}}

\usepackage{aliascnt}
\theoremstyle{plain}

\newtheorem{lemma}{Lemma}
\newaliascnt{corollary}{theorem}

\aliascntresetthe{corollary}
\newaliascnt{proposition}{theorem}

\aliascntresetthe{proposition}
\theoremstyle{definition}
\newaliascnt{definition}{theorem}

\aliascntresetthe{definition}
\theoremstyle{remark}
\newaliascnt{remark}{theorem}

\aliascntresetthe{remark}
\usepackage{gensymb}

\newcommand{\LN}{\mathrm{LN}}
\newcommand{\E}{\mathbb{E}}
\newcommand{\Var}{\mathrm{Var}}
\newcommand{\R}{\mathbb{R}}

\newcommand{\defeq}{\mathrel{\stackrel{\textnormal{\tiny def}}{=}}}

\newcommand{\CausalAttn}{\operatorname{CausalAttn}}
\newcommand{\MLP}{\operatorname{MLP}}
\newcommand{\softmax}{\operatorname{softmax}}

\newcommand{\BOV}{\mathbf{W_{\scriptscriptstyle\mathrm{OV}}}}

\newcommand{\xBOS}[1]{\mathbf{BOS}}
\newcommand{\firstlayermark}[1]{\ifnum#1=1 (1)\fi}
\newcommand{\wBOS}[1]{\mathbf{BOS}^{\prime\firstlayermark{#1}}}
\newcommand{\dBOS}[1]{\mathbf{d}_{\mathrm{BOS}}}
\newcommand{\bos}{\ensuremath{\mathrm{BOS}}\xspace}

\newcommand{\modelfull}{\textsc{12H}\xspace}
\newcommand{\modelone}{\textsc{1H}\xspace}
\newcommand{\lmbos}{NoPE LM\xspace}

\title{Position Without Positional Embeddings:\\
A Directional Mechanism in NoPE Transformers}

\author{%
  Matan Avitan\textsuperscript{\normalfont1}\quad
  Ido Nachum\textsuperscript{\normalfont2}\quad
  Yanai Elazar\textsuperscript{\normalfont1}\quad
  Yoav Goldberg\textsuperscript{\normalfont1,3} \\
  \textsuperscript{1}Bar-Ilan University, \textsuperscript{2}University of Haifa \\
  \textsuperscript{3}Allen Institute for Artificial Intelligence \\
  \texttt{\{\href{mailto:matan13av@gmail.com}{matan13av}, \href{mailto:yanaiela@gmail.com}{yanaiela}, \href{mailto:yoav.goldberg@gmail.com}{yoav.goldberg}\}@gmail.com}, \\
  \texttt{\href{mailto:inachum@univ.haifa.ac.il}{inachum@univ.haifa.ac.il}}
}

\renewcommand{\v}[1]{\mathbf{#1}}

\begin{document}

\maketitle

\section*{Abstract}

Autoregressive Transformers without positional embeddings (NoPE) can recover absolute position. A common explanation is that the causal attention can create a position-dependent variance signal, but this ignores LayerNorm which removes per-token scale.

We identify a two-layer mechanism that encodes position in the attention weight on a shared beginning-of-sequence (BOS) token. Because BOS participates in every prefix, the first attention layer writes the BOS direction into every position. The first layer’s MLP with its succeeding LayerNorm then makes the BOS projection nearly constant across later tokens while keeping it distinct at BOS.
In the second layer, each additional token contributes roughly the same amount to the attention denominator, so the share of attention paid to BOS decreases monotonically and predictably with position.
This weight follows $k/(k+i)$ at position $i$, for a fixed $k$. The attention output mixes the BOS value with the values of later tokens. Projecting this mixture onto the BOS direction makes the weight readable by downstream layers.

We verify the mechanism is not only theoretical but also emerges in trained NoPE transformer decoders, both when trained with a position-prediction loss and with a next-token-prediction language modeling loss. This is demonstrated by measurement and intervention-based experiments on three trained models.

\section{Introduction}
\label{sec:intro}

Transformers traditionally encode token location using \textit{positional embeddings} since they are believed to lack a mechanism to explicitly encode such information otherwise~\citep{vaswani2017attention, 2021rotary, alibi}.

Surprisingly, prior work shows that an autoregressive (causal-masked) Transformer without explicit position embedding
(\textbf{NoPE}: no positional embeddings) can still recover \emph{absolute position}
(e.g., the model can tell whether a token is the 5th token or the 50th)~\citep{haviv2022transformer, kazemnejad2023lenghGeneralization}.
In this paper we ask: \emph{\textbf{what is the mechanism by which NoPE transformers internally compute token position?}}

A natural place to look is the causal attention mask.
At position $i$, attention can only look at the prefix $0{:}i$.
That prefix gets longer as $i$ grows, so the attention output changes with $i$ even if the weights are the same.
Prior work formalizes this idea by showing a strong \emph{scale} / \emph{variance} trend:
if attention is close to uniform over the prefix, then the output is roughly an average of $(i{+}1)$ vectors,
so its variance shrinks with position $i$~\citep{chi-etal-2023-latent}.

However, most Transformers apply \emph{LayerNorm} ~\citep{ba2016layer} throughout the network.
LayerNorm rescales each token vector, so the raw variance trend cannot directly serve as the final position signal.
We therefore ask \emph{\textbf{what remains that can encode position after LayerNorm?}}

\paragraph{Our answer.} Thanks to the causal attention mask, the position signal for token $i$ is encoded in the attention weight $\alpha_{i,0}$ that token $i$ assigns to the first token in the sequence.
This on its own, however, is not sufficient as this value is internal to the attention computation and cannot be directly accessed by the rest of the network. The output $\mathbf{o_i}$ of the causal attention layer at position $i$ is a mixture of vectors (mixture of directions), weighted by the attention weights. The direction (vector) associated with $\alpha_{i,0}$ is a fixed vector associated with a ``beginning of sequence'' (BOS) token, a special token common in LLM training and inference, that is shared across all input sequences. After the first attention layer, some fraction of this BOS direction appears in all vectors contributing to the mixture. However, the input to the second attention layer is arranged such that input positions $>0$ have no BOS component, or a constant one (we describe this mechanism in detail below). Thus, the output of the second attention layer is a mixture of two directions of the form $\v{o_i} = \alpha_{i,0}\v{BOS}' + (1-\alpha_{i,0})\v{u}'$, where $\v{BOS}'$ and $\v{u}'$ are the value vectors of BOS and of the later tokens. This output is accessible to the rest of the network. A dot product with the direction of $\v{BOS}'$ reads $\alpha_{i,0}$ from it, up to a fixed scale and offset, where $\alpha_{i,0}$ encodes the position.
Unlike the scale, the directions are invariant to LayerNorm transformations.

\Cref{sec:denoise} describes these steps in detail and shows how network weights can implement them. Interestingly, some of the steps do not merely sidestep the LayerNorm, but rely on it.

\paragraph{Empirical evidence.} This mechanism is not only theoretical: empirical experiments show that trained NoPE transformer-decoders indeed arrive at the mechanism we present.  In NoPE decoder-transformers trained directly to predict position, the input to the second attention layer indeed has $\v{BOS}$ as the sole direction in the first input and a BOS projection near zero in the later inputs, and consequently its output follows $\v{o_i} = \alpha_{i,0}\v{BOS}' + (1-\alpha_{i,0})\v{u}'$. The network predicts positions with high accuracy, and interventions that break one of the steps hurt accuracy, while other interventions do not. We also train a six-layer NoPE language model on a next-token prediction loss, without explicit position supervision. Here, the mechanism is less clean: the inputs to the second attention layer have a fixed nonzero BOS projection also in $>0$ positions, and consequently each output $\v{o_i} = (\alpha_{i,0}+\epsilon_i)\v{BOS}' + (1-(\alpha_{i,0}+\epsilon_i))\v{u}'$ carries a small associated error $\epsilon_i$. Replacing the BOS attention weight with its average at each position barely affects next-token prediction. In contrast, randomly permuting these weights across positions increases perplexity by 3.8x. We speculate that the network did not fully converge to the precise mechanism because the position-prediction accuracy it achieved is sufficient for performing the next-token-prediction task it was trained on. \Cref{sec:denoise_evidence} reports these experiments.

\paragraph{To summarize:} we describe a mechanism by which NoPE transformers compute absolute token positions and which, unlike previous explanation attempts, survives the LayerNorm operations of real-world decoder transformers. LayerNorm rescales each token vector, so it removes most of a signal that is only in the scale. In our mechanism, position changes the direction of the activation, from $\v{BOS}'$ toward $\v{u}'$, and rescaling keeps this direction. The mechanism uses two attention layers and the MLP, residual connections and LayerNorms between them, as well as a special ``beginning of sequence'' token (which is common in real-world transformers). We demonstrate that the mechanism is not only theoretical, but is also attested in a NoPE transformer decoder trained for next-token-prediction.

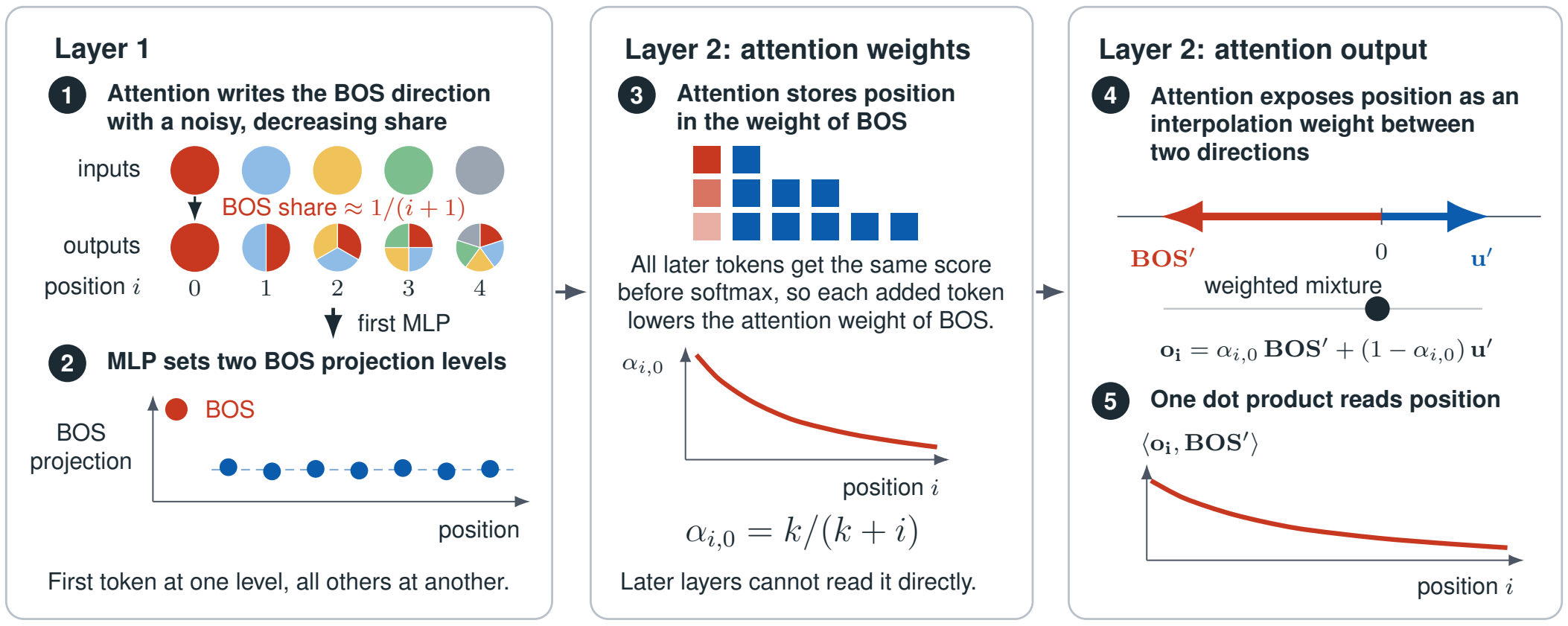
\begin{figure}[t]
\centering
\providecommand{\abos}{\alpha_{i,0}}
\resizebox{\linewidth}{!}{%
\begin{tikzpicture}[
  >=Latex,
  font=\fontfamily{phv}\fontsize{8.5}{10}\selectfont,
  stage/.style={font=\fontfamily{phv}\fontsize{9.5}{11}\selectfont\bfseries, text=figink, anchor=north west, align=left},
  steplabel/.style={font=\fontfamily{phv}\fontsize{8}{9.5}\selectfont\bfseries, text=figink, anchor=west},
  badge/.style={circle, fill=figink, text=white, inner sep=0pt, minimum size=4.5mm,
                font=\fontfamily{phv}\fontsize{8}{8}\selectfont\bfseries},
  note/.style={font=\fontfamily{phv}\fontsize{8}{9.5}\selectfont, text=figink, align=center},
  card/.style={fill=white, draw=figborder, line width=0.7pt, rounded corners=6pt},
  axis/.style={->, draw=figgray, line width=0.5pt},
  flow/.style={->, draw=figgray, line width=1.0pt},
  mean/.style={draw=figbos, line width=1.6pt},
  tick/.style={draw=figgray, line width=0.5pt}
]
\definecolor{figink}{HTML}{1C2B33}
\definecolor{figgray}{HTML}{4B5563}
\definecolor{figbos}{HTML}{C8371F}
\definecolor{figblue}{HTML}{0B5CAD}
\colorlet{figtok0}{figbos}
\definecolor{figtok1}{HTML}{8FBCE6}
\definecolor{figtok2}{HTML}{F0C25A}
\definecolor{figtok3}{HTML}{7DBE8E}
\definecolor{figtok4}{HTML}{9AA5B1}
\definecolor{figborder}{HTML}{B8C0CA}
\path[use as bounding box] (-1.15,-0.45) rectangle (17.6,7.05);

\path[card] (-1.05,-0.35) rectangle (5.46,6.95);
\path[card] (5.92,-0.35) rectangle (11.19,6.95);
\path[card] (11.62,-0.35) rectangle (17.5,6.95);
\node[stage] at (-0.6,6.7) {Layer 1};
\draw[flow] (5.5,3.55) -- (5.88,3.55);
\draw[flow] (11.23,3.55) -- (11.58,3.55);

\node[badge] at (-0.32,5.9) {1};
\node[steplabel, align=left] at (0.03,5.73) {Attention writes the BOS direction\\with a noisy, decreasing share};
\node[note, anchor=east] at (0.68,5.0) {inputs};
\node[note, anchor=east] at (0.68,4.08) {outputs};
\foreach \i in {0,...,4} {
  \pgfmathsetmacro{\x}{1.2+0.85*\i}
  \fill[figtok\i] (\x,5.0) circle (0.29);
  \ifnum\i=0 \fill[figtok0] (\x,4.08) circle (0.29);
  \else \foreach \j in {0,...,\i} {
    \pgfmathsetmacro{\s}{90-360*\j/(\i+1)}
    \pgfmathsetmacro{\e}{90-360*(\j+1)/(\i+1)}
    \fill[figtok\j, draw=white, line width=0.3pt] (\x,4.08) -- ++(\s:0.29) arc[start angle=\s, end angle=\e, radius=0.29] -- cycle;
  } \fi
  \node[note] at (\x,3.6) {$\i$};
}
\node[note, anchor=east] at (0.68,3.6) {position $i$};
\draw[->, figink, line width=0.8pt] (1.2,4.69) -- (1.2,4.39);
\node[note, anchor=west, text=figbos] at (1.4,4.54) {BOS share $\approx 1/(i+1)$};
\draw[->, figink, line width=1.2pt] (2.85,3.36) -- (2.85,2.98);
\node[note, anchor=west] at (3.02,3.18) {first MLP};

\node[badge] at (-0.32,2.7) {2};
\node[steplabel] at (0.03,2.7) {MLP sets two BOS projection levels};
\draw[axis] (0.7,1.05) -- (5.2,1.05);
\draw[axis] (0.7,1.05) -- (0.7,2.32);
\draw[figblue!50, densely dashed, line width=0.55pt] (1.4,1.43) -- (5.0,1.43);
\fill[figbos] (0.98,2.15) circle (3.8pt);
\node[note, anchor=west, text=figbos] at (1.2,2.15) {BOS};
\foreach \x/\y in {1.6/1.46,2.12/1.41,2.64/1.44,3.16/1.42,3.68/1.45,4.2/1.41,4.72/1.44} {
  \fill[figblue] (\x,\y) circle (3.0pt);
}
\node[note, anchor=east] at (0.58,1.68) {BOS\\projection};
\node[note, anchor=north east] at (5.2,0.95) {position};
\node[note, anchor=base] at (2.2,0.0) {First token at one level, all others at another.};

\begin{scope}[xshift=0.35cm]
\node[stage] at (5.85,6.7) {Layer 2: attention weights};
\node[badge] at (6.12,5.9) {3};
\node[steplabel, align=left] at (6.47,5.73) {Attention stores position\\in the weight of BOS};
\foreach \row/\last in {0/1,1/3,2/5} {
  \pgfmathsetmacro{\yy}{4.97-0.4*\row}
  \pgfmathtruncatemacro{\bosstrength}{100-30*\row}
  \fill[figbos!\bosstrength] (6.8,\yy) rectangle +(0.32,0.32);
  \foreach \j in {1,...,\last} {
    \fill[figblue] (6.8+0.47*\j,\yy) rectangle +(0.32,0.32);
  }
}
\node[note] at (8.2,3.52) {All later tokens get the same score\\before softmax, so each added token\\lowers the attention weight of BOS.};
\draw[axis] (6.7,1.55) -- (9.85,1.55);
\draw[axis] (6.7,1.55) -- (6.7,2.9);
\draw[mean] plot[smooth] coordinates {
  (6.83,2.80) (7.1,2.51) (7.5,2.24) (8.0,2.02)
  (8.65,1.86) (9.25,1.76) (9.7,1.70)};
\node[note, anchor=east] at (6.58,2.65) {$\abos$};
\node[note, anchor=north east] at (9.85,1.45) {position $i$};
\node[font=\fontsize{12}{13}\selectfont, text=figink] at (8.1,0.68) {$\abos=k/(k+i)$};
\node[note, anchor=base] at (8.05,0.0) {Later layers cannot read it directly.};
\end{scope}

\begin{scope}[xshift=1.0cm]
\node[stage] at (10.85,6.7) {Layer 2: attention output};
\node[badge] at (11.12,5.9) {4};
\node[steplabel, align=left] at (11.47,5.56) {Attention exposes position as an\\interpolation weight between\\two directions};
\draw[tick] (11.2,4.45) -- (16.25,4.45);
\draw[tick] (14.35,4.35) -- (14.35,4.55);
\node[note, anchor=north] at (14.35,4.25) {$0$};
\draw[->, figbos, line width=2.6pt] (14.35,4.45) -- (11.7,4.45);
\draw[->, figblue, line width=2.6pt] (14.35,4.45) -- (15.65,4.45);
\node[note, text=figbos, anchor=north] at (11.75,4.2) {$\mathbf{BOS}'$};
\node[note, text=figblue, anchor=north] at (15.55,4.2) {$\mathbf{u}'$};
\draw[figgray!35, line width=0.6pt] (11.75,3.35) -- (15.55,3.35);
\fill[figink] (14.3,3.35) circle (4.2pt);
\node[note, text=figink] at (13.3,3.60) {weighted mixture};
\node[note] at (13.7,2.85) {$\mathbf{o_i}=\abos\,\mathbf{BOS}'+(1-\abos)\,\mathbf{u}'$};

\node[badge] at (11.12,2.25) {5};
\node[steplabel] at (11.47,2.25) {One dot product reads position};
\draw[axis] (11.55,0.35) -- (16.05,0.35);
\draw[axis] (11.55,0.35) -- (11.55,1.5);
\draw[mean] plot[smooth] coordinates {
  (11.600,1.300) (12.000,1.089) (12.592,0.893) (13.333,0.733)
  (14.295,0.616) (15.184,0.544) (15.850,0.500)};
\node[note, anchor=west, text=figink] at (11.35,1.74) {$\langle\mathbf{o_i},\mathbf{BOS}'\rangle$};
\node[note, anchor=north east] at (16.05,0.27) {position $i$};
\end{scope}
\end{tikzpicture}%
}
\caption{\textbf{How do two layers encode position?}
Step~1 writes the BOS direction to every position, with a noisy share that decreases with position.
Step~2 sets two BOS projection levels, one for the first token and one for all later tokens.
Step~3 stores position in the BOS attention weight, which later layers cannot read directly.
Step~4 exposes position in the attention output, as an interpolation weight between two directions, $\mathbf{BOS}'$ and $\mathbf{u}'$.
Step~5 projects the attention output onto $\mathbf{BOS}'$. Like the BOS attention weight, this projection decreases strictly with position, so it uniquely determines absolute position.}
\label{fig:mechanism_overview}
\end{figure}

\section{Background and Related Work}
\label{sec:background}

Mechanistic interpretability seeks to reverse-engineer neural networks into interpretable computational components \citep{elhage2021mathematical, elhage2022toy}.
Circuits are pathways of parameters and activations that implement a function.
Prior work identified circuits such as induction heads and developed methods for automated circuit discovery \citep{olsson2022context, conmy2023towards}.
We use this framework to identify and validate a positional-encoding circuit in NoPE Transformers.

\citet{chi-etal-2023-latent} showed that self-attention output variance can encode token position without positional embeddings.
Near-uniform causal attention averages the value vectors in each prefix.
For independent value vectors, the per-dimension variance of this average scales as $1/(i+1)$ at position $i$.
The prefix-average variance therefore supplies a position-dependent scale signal.

LayerNorm removes most per-token scale \citep{ba2016layer}, which makes the raw variance trend an incomplete account of position decoding.
\citet{chi-etal-2023-latent} establish that a post-normalization variance discrepancy can remain.
Their result does not identify the end-to-end representation-space signal that a trained model reads as position.
We instead trace a directional signal through a two-layer circuit and measure it after normalization.

Prior work showed that NoPE Transformers can represent absolute position \citep{haviv2022transformer} and studied their length generalization \citep{kazemnejad2023lenghGeneralization}.

\citet{zuo2025position} found that representations of nearby positions are more similar than those of distant positions.
Our mechanism offers a candidate explanation.
The second attention output interpolates between two directions, $\v{BOS}'$ and $\v{u}'$, and the BOS attention weight sets the mixture.
This weight changes gradually with position, so nearby positions have similar mixtures.
This may explain the higher cosine similarity that Zuo et al.\ observe between nearby positions.

\newcommand{\denoisecenteredshare}[1]{\tilde\beta_{#1}}
\newcommand{\denoisebosattention}[2]{\alpha_{#1,0}\ifnum#2=1 ^{(1)}\fi}
\newcommand{\denoisemeanshare}[1]{\bar\beta_{#1}}
\newcommand{\denoiseeffectiveshare}[1]{T_{#1}}
\newcommand{\denoiseremainder}[1]{\mathbf{r}_{#1}}
\newcommand{\denoisemappedremainder}[1]{\mathbf{E}_{#1}^{(2)}}
\newcommand{\denoiseaxis}{\wBOS{1}}
\newcommand{\denoisebosscalar}{\|\wBOS{2}\|}
\newcommand{\denoiseerror}[1]{e_{#1}}
\newcommand{\denoisesalientattn}[1]{\alpha_{#1,<a}}

\newcommand{\abos}[0]{\alpha_{i,0}}
\renewcommand{\b}[0]{\v{BOS}}
\renewcommand{\dot}[2]{\left\langle #1, #2 \right\rangle}

\section{Setup and Notation}
\label{subsec:denoise_setup}
Vectors and matrices are indicated in bold.
Positions are indexed by $i\in\{0,\ldots,n-1\}$, with \bos at position~0, and $j\le i$ indexes a key in the causal prefix.
We use a pre-norm Transformer with residual width $d$.
For each layer $\ell$ and position $i$,
\[
\begin{aligned}
\v{x_i}^{(\ell)} &\defeq \LN(\v{h_i}^{(\ell-1)}),
& \v{o_i}^{(\ell)}
&\defeq \CausalAttn^{(\ell)}(\v{x_{0:i}}^{(\ell)}),
& \v{\tilde h_i}^{(\ell)} &\defeq \v{h_i}^{(\ell-1)}+\v{o_i}^{(\ell)}, \\
\v{m_i}^{(\ell)} &\defeq \MLP^{(\ell)}(\LN(\v{\tilde h_i}^{(\ell)})),
& \v{h_i}^{(\ell)} &\defeq \v{\tilde h_i}^{(\ell)}+\v{m_i}^{(\ell)}.
\end{aligned}
\]
For one head with attention weights $\alpha_{i,j}^{(\ell)}$, CausalAttn is:
\begin{equation}
\v{o_i}^{(\ell)}=\v{b}_{\mathrm{attn}}^{(\ell)}+\sum_{j=0}^{i}\alpha_{i,j}^{(\ell)}\BOV^{(\ell)}\v{x_j^{(\ell)}},
\qquad \BOV^{(\ell)}\defeq \v{W_O^{(\ell)}}\v{W_V^{(\ell)}},
\label{eq:denoise_attention}
\end{equation}
where the bias $\v{b}_{\mathrm{attn}}^{(\ell)}=\v{W_O^{(\ell)}}\v{b_V^{(\ell)}}+\v{b_O^{(\ell)}}$ is constant across positions.
In multi-head models, the attention update sums the head outputs.
We omit layer indices $(\ell)$ when they are clear from context.

A prime denotes a vector after $\BOV$, so $\v{x'_j}\defeq\BOV\v{x_j}$.
We write $\b$ for the input at position~0, and we call the tokens after it the later tokens.
The BOS projection of an input $\v{x_j}$ is $\dot{\v{x_j}}{\b}/\|\b\|^2$, so $\b$ itself has BOS projection one.

\section{The Mechanism}
\label{sec:denoise}
\label{subsec:denoise_mechanism}

\paragraph{Step 1: Causal averaging creates a noisy positional
signal in the BOS direction.}
The first attention layer adds the BOS direction to the
output at every position, and its share decreases as the
prefix grows.
Consider the near-uniform attention regime
(Appendix~\ref{app:xavier_uniform_attention}), where the
attention output at position $i$ is approximately the average
of the first $i+1$ value vectors. Since every sequence begins
with the same BOS token, this average contains the BOS value
with weight $1/(i+1)$.

In our pre-norm Transformer, attention operates on
LayerNorm-normalized embeddings, whereas the residual
connection carries the original embeddings, whose
per-feature standard deviation is $\sigma \ll 1$.
If the OV-transformed values have per-feature scale
$\tau$, the attention output has typical scale
$\tau/\sqrt{i+1}$. Thus, for
$i+1 \ll (\tau/\sigma)^2$, the attention output
dominates the residual, which we neglect below.

Let $\v{x'_j}$ denote the OV-transformed normalized
embedding at position $j$, rescaled to have approximately
unit per-feature variance, and let
$\b=\v{x'_0}$ be the fixed BOS vector.
Position~0 attends only to itself, so this vector is also the BOS input that the next steps use.
Assuming the value vectors point in nearly random directions
and are weakly correlated, LayerNorm gives
\begin{equation}
\LN(\v{\tilde h_i})
\approx
\underbrace{\frac{\b}{\sqrt{i+1}}}_{\text{fixed BOS signal}}
+
\underbrace{\frac{1}{\sqrt{i+1}}
\sum_{j=1}^{i}\v{x'_j}}_{\text{content-dependent term}}.
\label{eq:denoise_prefix_average}
\end{equation}
The first term provides a position-dependent signal
along the BOS direction. However, the other tokens
are generally not orthogonal to $\b$, so their
projections onto this direction introduce
content-dependent noise. The following lemma
quantifies the signal and error in this approximation.

\begin{lemma}[Layer-1 BOS projection, signal and error]
\label{lem:layer1_snr}
For $i>0$, suppose $\|\b\|^2=\Theta(d)$ and the centered cross-terms
$\langle \v{x'_j},\b\rangle$ obey the concentration bound
$\langle\sum_{j=1}^{i}\v{x'_j},\b\rangle=\Theta(\sqrt{id})$.
Then the BOS projection under the prefix-average approximation in \Cref{eq:denoise_prefix_average} satisfies:
\begin{equation}
\left\langle \LN(\v{\tilde h_i}) ,\b\right\rangle
\approx
\underbrace{\frac{\|\b\|^2}{\sqrt{i+1}}}_{\text{position signal}}
+
\underbrace{
\frac{\left\langle\sum_{j=1}^{i}\v{x'_j},\b\right\rangle}
{\sqrt{i+1}}
}_{\text{content error}}
=
\Theta\!\left(\frac{d}{\sqrt{i}}\right)
+
\Theta(\sqrt d).
\label{eq:denoise_layer1_signal_error}
\end{equation}
\end{lemma}
\emph{Proof in Appendix~\ref{app:proof_layer1_anchor}.}

The BOS signal is shared across sequences and decreases
as $1/\sqrt{i+1}$, whereas the content-dependent error
remains at scale $\Theta(\sqrt d)$.
Comparing these scales gives $\sqrt{d/i}$,
showing that the positional signal becomes
progressively less reliable as the sequence grows.
Thus, the first layer produces a noisy positional
signal even without training.
Step~2 shows how the first MLP uses this signal to separate BOS from later tokens.

\noindent\textbf{Step 2: The first MLP separates BOS from later tokens.}
The output of the first attention layer is a sequence of vectors $\v{o_i}$.
Their projection onto $\b$ decreases with position when averaged across sequences.
However, within individual sequences, it is too noisy to reliably decode position.
Then the first MLP turns this noisy signal into a distinction between BOS and later tokens.
After the following LayerNorm, the projection of $\v{x_i}$ onto $\b$ is high at position~$0$ and constant at a lower level for all $i\geq 1$.\footnote{This is a simplified construction. In some of our trained models, the activations at the first two positions have similarly high projections onto $\b$.}

There are many ways in which an MLP can be set to achieve this behavior. We describe here one such construction, based on a single-neuron ReLU MLP. This construction operates under a non-restrictive assumption of randomly-initialized embeddings and first-layer attention weights, as analyzed in the previous step. Training these can make the MLP behavior even easier to achieve.

For simplicity, we construct an MLP that satisfies a stronger condition.
Together with the following LayerNorm, it maps all later inputs $\v{x_i}$ to approximately the same vector $\v{u}$.
In the limit, they receive the same attention score in Step~3 and have the same value $\v{u'}$ in Step~4.
However, the mechanism only requires equal attention scores and equal value projections onto $\b'$ for the later tokens.
The remaining components can vary across tokens.

To achieve the stronger condition, the MLP adds nothing to position 0 but a long fixed vector $c\v{q}$ to every position $i\geq1$.
Here $c$ is a large constant, and $\v{q}$ is a fixed vector nearly orthogonal to $\b$.
For large $c$, the outer LN maps every position $i\geq1$ to about $\v{u}=\LN(\v{q})$, which shrinks the BOS projection toward 0.\footnote{Note that we still remain with a large $c\v{q}$ on the residual stream, which may dominate the following LayerNorms. This can be compensated for by the following attention layer, by including a corresponding scaling factor in its values-matrix. We omit this detail when discussing the next attention layer.}

The MLP tells position 0 apart from positions $i\geq1$ by the inner product of its input with $\b$.
By Lemma 1, this inner product is about $d$ at position 0 and $d/\sqrt{1+i} \pm \sqrt{di}/\sqrt{1+i}$ at position $i\geq1$.
So there is a margin $m>0$ such that $\dot{\b}{\LN(\v{o_i})} < d-m$ for all $i\geq1$.
We set the first layer of a single-neuron ReLU MLP to $\b$ with bias $-(d-m)$, and its second layer to $-c\v{q}/m$ with bias $c\v{q}$.
Therefore, the neuron is active only at position 0, where its output cancels the bias.
At every position $i\geq1$ the neuron is inactive, so the MLP output is the bias $c\v{q}$.
\\[0.3em]\noindent\textbf{Step 3: The second attention layer encodes position in attention weights.}
The second attention layer takes the input sequence $[\v{x_0}, \dots, \v{x_i}]$ and attends each of them to the BOS position. Coupled with causal attention, this results in attention weights $\alpha_{i,0}$ from token $i$ to the BOS position of the form $\frac{k}{k+i}$ for a constant $k$.

This can be realized by setting all query vectors $\v{q_i}$ to the constant $\v{BOS}$ using the bias term of the query transformation, and setting the key matrix to identity. Assume the later tokens all have the same BOS projection, lower than that of BOS. Then they all get the same attention score $s_{i,j\geq1}=\dot{\v{q_i}}{\v{k_j}}/\sqrt{d_h} = m_1$, and BOS gets the higher score $s_{i,0}=\|\b\|^2/\sqrt{d_h} = m_0$.

The attention weight $\abos$ from position $i$ to 0 is:
\begin{equation}
\abos=
\frac{1}{1+\sum_{j=1}^{i}\exp(s_{i,j}-s_{i,0})}
=
\frac{1}{1+i\exp(m_1-m_0)} = \frac{\exp(m_0-m_1)}{\exp(m_0-m_1)+i} = \frac{k}{k+i}
\label{eq:denoise_general_alpha}
\end{equation}

\textit{The weight $\abos$ now stores position.
However, later layers receive only the attention update, not the attention weights.}
\\[0.3em]\noindent\textbf{Step 4: The attention weights $\alpha_{i,0}$ are exposed in the attention outputs $\v{o_i}$.}
Without the constant bias $\v{b}_{\mathrm{attn}}$, the second layer attention outputs have the form
$\v{o_i}=\BOV(\abos\,\b+(1-\abos)\v{u}) = \abos\b' + (1-\abos)\v{u'}$,
where $\v{u}\perp\b$, and $\b'=\BOV\b$ and $\v{u'}=\BOV\v{u}$ are the values of BOS and of the later tokens. This follows from attention weights summing to 1, and the properties of the post-MLP attention inputs.

In the simple case $\BOV=\v{I}$, $\b'$ and $\v{u'}$ remain orthogonal, and projecting onto $\b'$ recovers $\abos$ directly. However, it need not be the identity matrix, and we indeed observe empirically that in some trained networks the transformed outputs $\b'$ and $\v{u'}$ are not orthogonal but opposite (have cosine $\approx -1$). Instead of a mixture between two independent directions, we get a mixture of two dependent directions. This dependency is useful, as it allows better position separation, as we discuss in the next step.
\\[0.3em]\noindent\textbf{Step 5: Attention weight encoding $i$ is extracted from the attention outputs.}
The value $\abos=\frac{k}{k+i}$ is monotonically decreasing in $i$ and sufficient to distinguish sequence positions.
It can be extracted from $\v{o_i}$ by a simple dot product with $\b'$, which can be performed by any following matrix in the network.

When $\b'\perp\v{u'}$, the dot product of the attention output
with $\b'$ is $\alpha_{i,0}\|\b'\|^2$.
More generally, the values of the later tokens may have a nonzero
but constant dot product with $\b'$, and we obtain
\begin{equation}
\dot{\v{o_i}}{\b'}
=
\alpha_{i,0}\|\b'\|^2
+(1-\alpha_{i,0})\dot{\v{u'}}{\b'}.
\label{eq:bos_projection_separation}
\end{equation}
The dot product is therefore an affine function of the BOS attention weight:
\[
\dot{\v{o_i}}{\b'} = \dot{\v{u'}}{\b'} + \Delta\cdot\abos,
\quad\text{where}\quad
\Delta = \|\b'\|^2 - \dot{\v{u'}}{\b'}
\]
is the difference between the two levels.
In particular, using
$\alpha_{i,0}=k/(k+i)$ from Step~3, the separation
between consecutive positions is
\begin{equation}
\left|\dot{\v{o_i}}{\b'}-\dot{\v{o_{i+1}}}{\b'}\right|
=
|\Delta|
\frac{k}{(k+i)(k+i+1)}.
\label{eq:adjacent_position_separation}
\end{equation}
A larger $|\Delta|$ increases the separation between consecutive positions.
Recall that $\Delta=\|\b'\|^2-\dot{\v{u'}}{\b'}$.
When the two vectors are orthogonal, their inner product is zero.
When they point in opposite directions, their inner product is negative, so subtracting it increases $\Delta$.
For fixed norms, this gives the largest possible separation between consecutive positions.
Interestingly, we observe nearly opposite directions in trained models.
This completes the mechanism.

The derivation assumes that the values of the later tokens have a
common projection on $\b'$. This need not hold
exactly: the first MLP may leave position- and
sequence-dependent variations in the BOS projection, and the
OV transformation may introduce additional variation
in the projected values. Such deviations add noise
to $\dot{\v{o_i}}{\b'}$, but the same mechanism remains effective
when the resulting fluctuations are small relative
to the positional separation in
\Cref{eq:adjacent_position_separation}.

At this stage, the representation encodes position monotonically but nonlinearly.
How can the network recover position with a linear readout?
We find that the following LayerNorm makes the BOS projection approximately linear in position over the training context.
\Cref{app:step6} explains how this happens.

\newcommand{\denoisefigurelevel}{c_{\mathrm{fig}}}
\newcommand{\denoisefigureinverse}[1]{\widehat\alpha_{#1,\mathrm{fig}}}
\section{Empirical Evidence}
\label{sec:denoise_evidence}

We validate the presence of the mechanism of \Cref{sec:denoise} in three trained NoPE models of increasing complexity.
\modelone and \modelfull are two-layer models with one and twelve attention heads per layer, trained directly on a position-prediction task.
\lmbos is a six-layer model with twelve attention heads per layer, trained for next-token prediction, without any position-related loss.
We start by measuring intermediate network quantities and show they match the behavior described by the mechanism (\S\ref{subsec:measurements}).
We then intervene on these quantities to test their role in position prediction (\S \ref{subsec:causal}). The text includes results for 1H and \lmbos, and the \modelfull results are reported in Appendix \S\ref{app:denoise_position_steps}.
\\[0.3em]\noindent\textbf{Data and splits.}
All models train on OpenWebText \citep{openwebtext} sequences of length $L=1024$, with \bos at position~0.
Every measurement, probe, and intervention uses the same 1{,}600 held-out evaluation sequences.
A probe maps one activation or one scalar to a position, and we fit each probe on 320 separate sequences.
A linear probe is an affine map, and a nonlinear probe is an MLP with one hidden layer of 64 units.
\Cref{app:denoise_empirical_details} gives the remaining protocol.
\\[0.3em]\noindent\textbf{Models, training and head selection.}
All models are pre-norm Transformers with $d=768$.
\modelone and \modelfull use Xavier-initialized attention \citep{glorot2010understanding}.
They train all parameters for 20{,}000 steps, and we use the checkpoint with the best validation loss.
We evaluate \lmbos at its final checkpoint, at iteration 20{,}000.
In multi-head models, we study second-layer heads whose reference \bos weight is more than ten times the mean weight per token after BOS.
In \lmbos, seven heads pass this rule, and we illustrate head~1, which has the largest ratio, 607.7.
\Cref{app:details} gives the training details, and \Cref{app:denoise_empirical_details} describes the other position models.
\\[0.3em]\noindent\textbf{Position prediction measurement.}
We report the coefficient of determination $R^2$ between predicted and true positions over all positions 0 to 1023.
A negative $R^2$ means that the predictions are worse than predicting the mean position.
We also quote the mean absolute error (MAE) in tokens where the scale is informative.
For 1H and 12H, the predicted position is naturally the output of the regression head. For \lmbos, the next-token-prediction model, we fit a linear probe on the second-layer post-MLP residual activation, fitted on the 320 separate sequences.
\\[0.3em]\noindent\textbf{Notation for measured quantities.}
As in \S\ref{sec:denoise}, $\wBOS{2}=\BOV\b$, and a projection on it is a dot product divided by $\|\wBOS{2}\|$. A superscript $(1)$ marks the first layer.
Step~2 measures the BOS projection of the inputs before and after the first MLP, with the second layer's LayerNorm applied to both.
For Steps~4 and~5 we measure projections on $\wBOS{2}$.

In some cases the MLP retains the high BOS projection not only on the first token but on the first $a$ tokens.
From here on, the later tokens are the tokens at positions $j\ge a$.
\modelone and \modelfull have $a=2$, and \lmbos has $a=1$.
The weight on BOS alone is $\abos$, while $\denoisesalientattn{i}\defeq\sum_{j<a}\alpha_{i,j}$ sums the attention over the first $a$ tokens.
We call $\log k=m_0-m_1$ (\Cref{eq:denoise_general_alpha}) the score advantage of BOS.

As in Step~4, $\v{o_i}$ excludes the bias $\v{b}_{\mathrm{attn}}$.
With $\v{u'}$ now the mean value of the later tokens, we get
\begin{equation}
\begin{aligned}
\langle\v{o_i},\wBOS{2}\rangle
&=\denoisesalientattn{i}\|\wBOS{2}\|^2
+(1-\denoisesalientattn{i})\langle\v{u'},\wBOS{2}\rangle+\denoiseerror{i},
\\
\denoisesalientattn{i}
&\approx\frac{\langle\v{o_i},\wBOS{2}\rangle-\langle\v{u'},\wBOS{2}\rangle}{\Delta}.
\end{aligned}
\label{eq:denoise_scalar_background}
\end{equation}
The error $\denoiseerror{i}$ accounts for deviations of individual value projections from the two fixed projections assumed in Step~5.
We can therefore estimate the total attention weight on the first $a$ tokens from the attention output alone.
The estimate is exact when $\denoiseerror{i}=0$.
Otherwise, its error is $\denoiseerror{i}/\Delta$.
For $a=1$, it reads $\abos$, and for $a=2$, it reads the combined attention on keys~0 and~1.

\subsection{Empirical Measurements}
\label{subsec:measurements}

\begin{figure}[t]
\centering
\includegraphics[width=\linewidth]{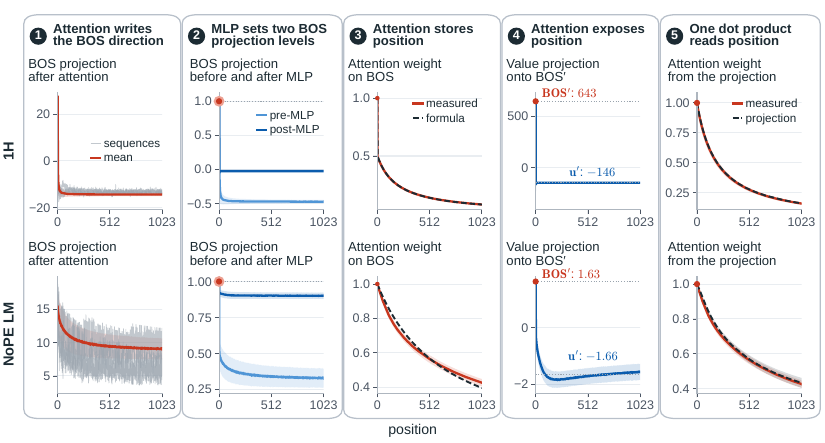}
\caption{\textbf{Each step of the mechanism appears in both a position model and a language model.}
Columns follow Steps~1 to~5 of \S\ref{sec:denoise}, rows show \modelone and \lmbos, and bands show within-position standard deviations.
Step~1 shows the BOS projection after the first attention layer, with single sequences in gray, and Step~2 shows it before and after the first MLP.
Step~2 divides the projection so that BOS has the value 1, and Step~1 does not.
Step~3 compares BOS attention with the mechanism's formula, and Step~4 shows the value projections on $\wBOS{2}$.
Step~5 compares the measured \bos attention, on keys~0 and~1 in \modelone, with the value that \Cref{eq:denoise_scalar_background} reads from the attention output.}
\label{fig:step_evidence}
\end{figure}

For each trained model, we identify the heads implementing the mechanism, measure quantities relating to each of the described steps, and show they match the predicted behavior. Results are summarized in     \Cref{fig:step_evidence} and \Cref{tab:position_readouts}.

\noindent\textbf{Step 1: The first attention layer adds a noisy BOS direction correlated with position.}
With Xavier initialization, the \bos signal decays as \Cref{lem:layer1_snr} predicts, until the noise becomes greater than the signal after position 82.
We measure the BOS projection of $\LN(\v{\tilde h_i})$, with a LayerNorm without learned weights.
We project on the \bos vector after the first-layer value and output matrices.
Layer-1 attention is close to uniform, with entropy at 0.980 of its maximum.
The \bos projection averaged over sequences falls as $1/\sqrt{i+1}$ up to scale and offset, with $R^2=0.993$.
The ratio of this average to the standard deviation across sequences falls as $(i+1)^{-0.60}$, close to the predicted $i^{-0.5}$.

Training makes Layer-1 attention less uniform in \modelone, with entropy at 0.968 of its maximum.
The noise is then greater than the signal already after position 7.
Over all positions, the \bos projection averaged over sequences falls steadily, with Spearman correlation $-0.938$.
However, the network sees only single sequences, and these are noisy around the average, with a median correlation of only $-0.168$ (Step~1 in \Cref{fig:mechanism_overview} and \Cref{fig:app_step1_sequences}).
A nonlinear probe on the \bos projection reaches $R^2=0.127$ and MAE 234.9 tokens, while predicting the median gives an MAE of 256.0 tokens.

\begin{table}[t]
\centering
\small
\caption{\textbf{Second-layer BOS attention weights and output projections decode position accurately.}
We report $R^2$ and the MAE in tokens.
The step column identifies the corresponding mechanism step.
The constant prediction and the trained position predictor provide reference errors.
The analytical BOS attention formula uses one fitted score advantage $\log k$.}
\label{tab:position_readouts}
\setlength{\tabcolsep}{4pt}
\begin{tabular}{@{}c l rr rr rr@{}}
\toprule
 & & \multicolumn{2}{c}{\modelone} & \multicolumn{2}{c}{\modelfull} & \multicolumn{2}{c}{\lmbos} \\
\cmidrule(lr){3-4}\cmidrule(lr){5-6}\cmidrule(lr){7-8}
Step & Readout & $\uparrow R^2$ & $\downarrow$MAE & $\uparrow R^2$ & $\downarrow$MAE & $\uparrow R^2$ & $\downarrow$MAE \\
\midrule
n/a & constant prediction & 0.000 & 256.0 & 0.000 & 256.0 & 0.000 & 256.0 \\
\addlinespace
1 & First-layer \bos projection, nonlinear & 0.127 & 234.9 & 0.161 & 229.6 & 0.184 & 223.4 \\
\addlinespace
3 & \bos attention, mechanism formula & 0.999 & 3.4 & 0.999 & 7.1 & 0.936 & 53.6 \\
 & \bos attention, nonlinear & 0.999 & 4.0 & 0.999 & 6.0 & 0.959 & 40.2 \\
\addlinespace
5 & projection $\langle\v{o_i},\wBOS{2}\rangle$ (1 head), nonlinear & 0.996 & 5.4 & 0.997 & 5.0 & 0.954 & 43.9 \\
 & projections $\langle\v{o_i},\wBOS{2}\rangle$ (all heads), nonlinear & 0.996 & 5.4 & 0.997 & 8.2 & 0.993 & 15.8 \\
\addlinespace
n/a & trained predictor & 0.998 & 2.3 & 0.999 & 1.7 & 0.992 & 18.8 \\
\bottomrule
\end{tabular}

\end{table}

\lmbos shows the same pattern, so its Layer-1 \bos term also orders positions only on average.
From $i=1$ to $i=1000$, the BOS projection averaged over sequences falls from 15.4 to 9.1, and its standard deviation falls only from 2.6 to 1.6.
This average orders positions with Spearman correlation $-0.991$, but the median single-sequence correlation is only $-0.342$.
Its nonlinear probe reaches MAE 223.4 tokens.

A second layer makes position prediction more precise.
A one-layer position model reaches MAE 30.3 tokens (\Cref{tab:depth_comparison}).
Its error grows with position as Step~1 predicts, from 4.9 tokens at positions 0 to 15 to 33.1 at positions 128 to 1023.
A second layer reduces the error more than tenfold, to MAE 2.3 tokens.
\\[0.3em]\noindent\textbf{Step 2: The first MLP separates BOS from later tokens.}
We compare the BOS projection before and after the first MLP, to test whether it stays high on the first token and becomes a small constant on the later tokens.
At the later tokens $j\ge2$, the mean BOS projection moves from $-0.464$ to $-0.025$, which acts effectively as a \bos-removal.
Averaged over sequences, the BOS projections of different later positions differ by up to 0.972 before the MLP and by at most 0.030 after it.
At a single position, the standard deviation across sequences falls from 0.035 to 0.002 on average.

Positions 0 and 1 of \modelone keep a BOS projection close to one, because their residual activations are larger than their MLP updates.
Thus \modelone has $a=2$ BOS-salient positions.
Their residual activations have norms 168.7 and 162.4, against 109.0 and 107.3 for their MLP updates.
At the later tokens, the mean residual norm is only 26.2, against 171.4 for the MLP update.

In \lmbos, the behavior is less precise. The first MLP sets the later tokens to a common BOS projection level of 0.903 and reduces the variation around it.
Averaged over sequences, the BOS projections of different later positions differ by up to 0.183 before the MLP and by at most 0.023 after it.
At a single position, the standard deviation across sequences falls from 0.074 to 0.022 on average.
Step~3 allows this approximately constant nonzero level, because BOS stays about 0.1 above it.
\\[0.3em]\noindent\textbf{Step 3: The second attention layer encodes position in BOS attention weights.}
How well does the second-layer BOS attention weight $\abos$ follow the mechanism's formula (\Cref{eq:denoise_general_alpha})?
The measured weights closely follow the formula in both models (see \Cref{fig:step_evidence} Step 3 and \Cref{fig:attn_maps_1h}).
We fit $k$ on 320 sequences outside the evaluation set and compare the formula with the weights of the evaluation sequences.
In \lmbos, $\log k=6.51$ and the formula explains the weights with $R^2=0.954$.
In \modelone, two keys share the BOS attention, so the formula becomes $k/(2k+i-1)$ (\Cref{eq:denoise_general_alpha}).
With $\log k=4.58$, it explains the weights with $R^2=0.998$.
\\[0.3em]\noindent\textbf{Step 4: The attention layer exposes BOS attention weights in the attention output: the role of $\BOV$.}
We measure how well the second-layer values form two fixed levels on $\wBOS{2}$, one for BOS and the other for the later tokens.
The attention output is a weighted average of the values, so the later tokens enter its projection through the projection of their mean value $\v{u'}$ (\Cref{eq:denoise_scalar_background}).

In \modelone, the \bos value and the later values point in opposite directions, with median cosine $-0.996$, so the levels have opposite signs: $\|\wBOS{2}\|=643.0$ and $\langle\v{u'},\wBOS{2}\rangle/\|\wBOS{2}\|=-145.5$.
Projections at positions $\ge 2$ vary around the later level with standard deviation 7.4, less than 1\% of the gap of 788.6.
Head~1 of \lmbos shows a weaker version, with median cosine $-0.771$, levels $1.631$ and $-1.652$, and standard deviation 0.35, 10.5\% of the gap of 3.28.

Therefore, the projection does more than expose the attention weight.
The difference between the two levels scales the weight, so consecutive positions lie further apart and are easier to distinguish.
\\[0.3em]\noindent\textbf{Step 5: A projection extracts BOS attention weights from the attention output.}
We measure how well the interpolation between the two levels predicts $\langle\v{o_i},\wBOS{2}\rangle$, and how much position this projection carries.
The levels are fixed and $\denoisesalientattn{i}$ decreases with position, so $\langle\v{o_i},\wBOS{2}\rangle$ decreases with position, and position can be read from a single sequence.

In \modelone, we predict $\langle\v{o_i},\wBOS{2}\rangle$ from each sequence's measured attention weights $\denoisesalientattn{i}$ and the two levels of Step~4 (\Cref{eq:denoise_scalar_background}).
The prediction explains 98.8\% of its variance.
The projection orders positions with Spearman correlation $-1.000$ in each of the 1600 sequences.
A nonlinear probe on $\langle\v{o_i},\wBOS{2}\rangle$ alone reaches $R^2=0.996$ and MAE 5.4 tokens.

In head~1 of \lmbos, the same prediction explains $\langle\v{o_i},\wBOS{2}\rangle$ with $R^2=0.985$.
A nonlinear probe reads position from this single projection with MAE 43.9 tokens, which is 4.3\% of the 1024 positions.
The position signal also spreads over the other heads, and a nonlinear probe on the whole second-layer attention update improves the MAE to 13.9 tokens.
The residual activation after the second layer adds word content to this update, and on it the nonlinear probe reaches only 17.5 tokens and the linear probe 18.8 tokens, so position is linearly available at this stage.

\subsection{Causal Evidence}
\label{subsec:causal}
We now show by interventions that the measured values contribute to position prediction, and that edits of each step change the trained readouts as the mechanism predicts (\Cref{tab:interventions}).

Each intervention edits one quantity of \Cref{sec:denoise} and recomputes all later activations.
A mechanism edit replaces a quantity by the value that the mechanism predicts, so decoding should survive.
An ablation removes a property that a step needs, so decoding should fail.
We keep the trained position readout fixed after each edit, so $R^2$ measures its position accuracy under the intervention.
For \lmbos, we also report the increase in next-token loss with its perplexity multiplier.

Every edit has a control that applies the same operation along a random direction.
Every control keeps $R^2$ at 0.992 or higher and raises the loss of \lmbos by at most 0.0008.

Input-projection edits change the centered BOS projection of the second-layer inputs, which we measure relative to the reference mean of the tokens after BOS.
It is one at BOS and has mean zero over these reference tokens (Appendix \ref{app:denoise_centering}).
An input-projection edit changes it only in the inputs of the keys or of the values, and keeps the inputs of the queries unchanged.
Value-projection edits act on the values $\v{x'_j}$ in each selected head.
They change only the value projection $\langle\v{x'_j},\wBOS{2}\rangle/\|\wBOS{2}\|$.

\begin{table}[htbp]
\centering
\small
\caption{\textbf{Removing the first-layer BOS term or collapsing the value projections destroys position prediction in all three models.}
We report $R^2$ of each model's trained readout, and the increase in next-token loss for \lmbos.
Value-projection edits change only the projection of each value $\v{x'_j}$ on $\wBOS{2}$, and keep the attention weights.
They act on each selected head, which is one head in \modelone, six in \modelfull, and seven in \lmbos.
The control row reports the lowest $R^2$ and the largest loss increase over the random-direction versions of all edits.}
\label{tab:interventions}
\setlength{\tabcolsep}{3pt}
\resizebox{\linewidth}{!}{\begin{tabular}{@{}l c l rrr r l@{}}
\toprule
 & & & \multicolumn{3}{c}{$R^2$} & \lmbos & \\
\cmidrule(lr){4-6}
 & Step & Intervention & \modelone & \modelfull & \lmbos & loss increase & \\
\midrule
 & & none (baseline) & 0.998 & 0.999 & 0.992 & 0.0000 & \\
 & & random-direction controls & 0.998 & 0.998 & 0.992 & 0.0008 & \\
\addlinespace
\ldelim\{{3}{5mm}[{\rotatebox[origin=c]{90}{\scriptsize mechanism}}] & 2 & BOS projection $\to$ later-token mean, key and value inputs & 0.985 & 0.968 & 0.953 & 0.0160 &  \\
 & 3 & $\denoisebosattention{i}{2}\to\bar\alpha_i$ & 0.998 & 0.998 & 0.978 & 0.0016 &  \\
 & 4--5 & $\langle\v{x'_j},\wBOS{2}\rangle\to\langle\v{u'},\wBOS{2}\rangle$ for $j\ge a$, common later projection & 0.979 & 0.951 & 0.956 & 0.0145 &  \\
\addlinespace
 & 1 & $\denoisebosattention{i}{1}\wBOS{1}\to0$ in the first attention output & $-4.64$ & $-0.25$ & $-15.77$ & 3.7293 & \rdelim\}{7}{5mm}[{\rotatebox[origin=c]{270}{\scriptsize ablation}}] \\
 & 2 & BOS projection $\to$ pre-MLP value, key and value inputs & 0.152 & 0.996 & $-0.67$ & 0.8417 &  \\
 & 3 & centered BOS projection $\to0$ in key inputs & $-4.22$ & $-0.22$ & $-14.93$ & 2.7531 &  \\
 & 3 & $\denoisebosattention{i}{2}\to\denoisebosattention{\pi(i)}{2}$, random permutation $\pi$ & 0.500 & 0.478 & 0.511 & 1.3219 &  \\
 & 4 & centered BOS projection $\to0$ in value inputs & $-4.64$ & $-0.19$ & $-19.76$ & 3.5492 &  \\
 & 4 & $\langle\v{x'_j},\wBOS{2}\rangle\to\langle\v{u'},\wBOS{2}\rangle$ for $j<a$, collapse the two projection levels & $-4.48$ & $-0.20$ & $-7.93$ & 2.0557 &  \\
 & 5 & $\langle\v{o_i},\wBOS{2}\rangle\to0$ in the attention update & $-1.27$ & $-0.65$ & 0.708 & 0.8449 &  \\
\bottomrule
\end{tabular}
}
\end{table}

\paragraph{Step 1: Removing the first-layer BOS term destroys position prediction.}
Removing the \bos term from the Layer-1 attention update lowers $R^2$ to $-4.64$ in \modelone.
In \lmbos, it lowers $R^2$ to $-15.77$ and raises the loss by 3.729 (41.6x perplexity).
\\[0.3em]\noindent\textbf{Step 2: Undoing the first MLP's BOS separation destroys position prediction in both position and next-token models.}
In the key and value inputs of every later token, we restore the \bos projection that it had before the first MLP and keep every other component.
This edit lowers $R^2$ from 0.998 to 0.152 in \modelone, while its random-direction control stays at 0.998.
In \lmbos, $R^2$ falls from 0.992 to $-0.67$, and the loss rises by 0.842 (2.3x perplexity).
If these inputs get the common mean projection instead, $R^2$ stays at 0.985 in \modelone.
In \lmbos, this edit lowers $R^2$ only to 0.953 and raises the loss by 0.016.
\modelfull depends less on the common level, because the pre-MLP projections keep its $R^2$ at 0.996 and raise MAE from 1.7 to 11.0 tokens.
\\[0.3em]\noindent\textbf{Step 3: Position prediction depends on the position-dependent BOS attention weights.}
BOS gets a higher attention score than the later tokens because its key input has a higher BOS projection.
Raising the centered projection of every later token by $\delta$ should lower the score advantage from $\log k$ to $(1-\delta)\log k$.
The measured drop per unit of $\delta$ is 4.58 in \modelone, equal to the fitted $\log k$.
In \lmbos it is 6.70, against the fitted 6.51.
Removing the \bos projection from the key inputs lowers $R^2$ to $-4.22$ in \modelone.
In \lmbos, it lowers $R^2$ to $-14.93$ and raises the loss by 2.753 (15.7x perplexity).

The readout uses the \bos weight as a function of position.
We replace each sequence's \bos weight by $\bar\alpha_i$, its average at the same position over 160 other sequences.
This keeps $R^2$ at 0.998 in \modelone, so position-wise mean weights preserve the trained readout's accuracy.
In \lmbos, it keeps $R^2$ at 0.978 and raises the loss by only 0.0016.
A random permutation of the weight on key~0 lowers $R^2$ only to 0.500 in \modelone, because key~1 also counts the prefix and the edit keeps its weight ($a=2$).
In \lmbos, a random permutation over positions lowers $R^2$ to 0.511 and raises the loss by 1.322 (3.8x perplexity).
\\[0.3em]\noindent\textbf{Step 4: Collapsing the two value projection levels destroys position prediction.}
Removing the \bos projection from the value inputs lowers $R^2$ to $-4.64$ in \modelone.
In \lmbos, it lowers $R^2$ to $-19.76$ and raises the loss by 3.549 (34.8x perplexity).
Moving the BOS value projection onto the later level lowers $R^2$ to $-4.48$ in \modelone.
In \lmbos, it gives $R^2=-7.93$ and raises the loss by 2.056 (7.8x perplexity).
The LM therefore uses the two levels for next-token prediction.
\\[0.3em]\noindent\textbf{Step 5: The trained position readout uses the BOS projection of the attention output.}
Removing the projection from the attention update lowers $R^2$ to $-1.27$ in \modelone.
In \lmbos, removing the $\wBOS{2}$ projections of the selected heads leaves the probe at $R^2=0.708$, but raises the loss by 0.845 (2.3x perplexity).

The common-projection intervention sets every later value projection to the later level and keeps $R^2$ at 0.979 in \modelone.
In the position models, BOS and position~1 keep their measured value projections.
Fixing the later value projections preserves accurate position prediction, although the drop from 0.998 shows that the readout uses some of their variation.
\modelfull uses more of it, with $R^2=0.951$ under the same intervention.
In \lmbos, the same edit gives $R^2=0.956$ and a loss increase of 0.0145, because the LM readout also uses the remaining value variation.
The LM edits affect shared inputs or several heads.
Their loss effects can therefore include changes to content processing.

\FloatBarrier

\section{Conclusion}
We present a mechanism by which transformer decoders without explicit position information can still recover position. Unlike previous attempts, our mechanism survives LayerNorm. The mechanism we describe is not only theoretical but also supported by empirical measurements and causal intervention experiments on trained transformer-decoders and a Language Model.

\section{Limitations}
\label{sec:limitations}
\noindent\textbf{The mechanism needs a fixed first token.}
Every step counts the prefix with respect to \bos at position~0.
A model trained without a fixed first token must find another anchor.
Natural language follows Zipf's law \citep{zipf1949human}, so a few tokens, such as ``the'' and ``a'', occur in almost every prefix.
A network can use these tokens as anchors, similar to \bos, but we leave this for future work.
\\[0.3em]\noindent\textbf{Other architectures can use the anchor direction (\bos) differently.}
The idea behind the mechanism is general.
Causal attention sends one fixed direction, here the \bos direction, to every position, and its share changes with position.
LayerNorm mainly changes the scale of each token, so this anchor direction survives it and can carry position.
The steps that we derive and test are specific to decoder-only NoPE Transformers with LayerNorm.
Architectures with other changes, such as RMSNorm, can use the same direction through different steps, which need empirical validation.

\bibliographystyle{plainnat}
\bibliography{references}

@inproceedings{chi-etal-2023-latent,
    title = "Latent Positional Information is in the Self-Attention Variance of Transformer Language Models Without Positional Embeddings",
    author = "Chi, Ta-Chung  and
      Fan, Ting-Han  and
      Chen, Li-Wei  and
      Rudnicky, Alexander  and
      Ramadge, Peter",
    editor = "Rogers, Anna  and
      Boyd-Graber, Jordan  and
      Okazaki, Naoaki",
    booktitle = "Proceedings of the 61st Annual Meeting of the Association for Computational Linguistics (Volume 2: Short Papers)",
    month = jul,
    year = {2023},
    address = "Toronto, Canada",
    publisher = "Association for Computational Linguistics",
    url = "https://aclanthology.org/2023.acl-short.102/",
    doi = "10.18653/v1/2023.acl-short.102",
    pages = "1183--1193",
}

@inproceedings{vaswani2017attention,
  title = {Attention is All You Need},
  author = {Vaswani, Ashish and Shazeer, Noam and Parmar, Niki and Uszkoreit, Jakob and Jones, Llion and Gomez, Aidan N and Kaiser, {\L}ukasz and Polosukhin, Illia},
  booktitle = {Advances in Neural Information Processing Systems},
  volume = {30},
  year = {2017},
  pages = {5998--6008},
  url = {https://papers.nips.cc/paper/7181-attention-is-all-you-need.pdf}
}

@inproceedings{alibi,
  title = {Train Short, Test Long: Attention with Linear Biases Enables Input Length Extrapolation},
  author = {Press, Ofir and Smith, Noah A. and Lewis, Mike},
  booktitle = {International Conference on Learning Representations},
  year = {2022},
  url = {https://openreview.net/forum?id=R8sQPpGCv0}
}

@inproceedings{kazemnejad2023lenghGeneralization,
 author = {Kazemnejad, Amirhossein and Padhi, Inkit and Natesan Ramamurthy, Karthikeyan and Das, Payel and Reddy, Siva},
 booktitle = {Advances in Neural Information Processing Systems},
 editor = {A. Oh and T. Naumann and A. Globerson and K. Saenko and M. Hardt and S. Levine},
 pages = {24892--24928},
 publisher = {Curran Associates, Inc.},
 title = {The Impact of Positional Encoding on Length Generalization in Transformers},
 url = {https://proceedings.neurips.cc/paper_files/paper/2023/file/4e85362c02172c0c6567ce593122d31c-Paper-Conference.pdf},
 volume = {36},
 year = {2023}
}

@misc{elhage2021mathematical,
   title = {A Mathematical Framework for Transformer Circuits},
   author = {Elhage, Nelson and Nanda, Neel and Olsson, Catherine and Henighan, Tom and Joseph, Nicholas and Mann, Ben and Askell, Amanda and Bai, Yuntao and Chen, Anna and Conerly, Tom and DasSarma, Nova and Drain, Dawn and Ganguli, Deep and Hatfield-Dodds, Zac and Hernandez, Danny and Jones, Andy and Kernion, Jackson and Lovitt, Liane and Ndousse, Kamal and Amodei, Dario and Brown, Tom and Clark, Jack and Kaplan, Jared and McCandlish, Sam and Olah, Chris},
   year = {2021},
   howpublished = {Transformer Circuits Thread},
   note = {https://transformer-circuits.pub/2021/framework/index.html}
}

@misc{elhage2022toy,
   title = {Toy Models of Superposition},
   author = {Elhage, Nelson and Hume, Tristan and Olsson, Catherine and Schiefer, Nicholas and Henighan, Tom and Kravec, Shauna and Hatfield-Dodds, Zac and Lasenby, Robert and Drain, Dawn and Chen, Carol and Grosse, Roger and McCandlish, Sam and Kaplan, Jared and Amodei, Dario and Wattenberg, Martin and Olah, Christopher},
   year = {2022},
   howpublished = {Transformer Circuits Thread},
   url = {https://transformer-circuits.pub/2022/toy_model/index.html}
}

@misc{olsson2022context,
   title = {In-context Learning and Induction Heads},
   author = {Olsson, Catherine and Elhage, Nelson and Nanda, Neel and Joseph, Nicholas and DasSarma, Nova and Henighan, Tom and Mann, Ben and Askell, Amanda and Bai, Yuntao and Chen, Anna and others},
   year = {2022},
   howpublished = {Transformer Circuits Thread},
   url = {https://transformer-circuits.pub/2022/in-context-learning-and-induction-heads/index.html}
}

@inproceedings{conmy2023towards,
   title = {Towards automated circuit discovery for mechanistic interpretability},
   author = {Conmy, Arthur and Mavor-Parker, Augustine and Lynch, Aengus and Heimersheim, Stefan and Garriga-Alonso, Adri{\`a}},
   booktitle = {Advances in Neural Information Processing Systems},
   volume = {36},
   year = {2023}
}

@inproceedings{haviv2022transformer,
    title = "Transformer Language Models without Positional Encodings Still Learn Positional Information",
    author = "Haviv, Adi and Ram, Ori and Press, Ofir and Izsak, Peter and Levy, Omer",
    booktitle = "Findings of the Association for Computational Linguistics: EMNLP 2022",
    month = dec,
    year = {2022},
    address = "Abu Dhabi, United Arab Emirates",
    publisher = "Association for Computational Linguistics",
    url = "https://aclanthology.org/2022.findings-emnlp.99",
    pages = "1382--1390"
}

@inproceedings{zuo2025position,
    title = "Position Information Emerges in Causal Transformers Without Positional Encodings via Similarity of Nearby Embeddings",
    author = "Zuo, Chunsheng and others",
    booktitle = "Proceedings of the 31st International Conference on Computational Linguistics (COLING 2025)",
    year = {2025},
    url = "https://aclanthology.org/2025.coling-main.632.pdf"
}

@inproceedings{glorot2010understanding,
  title = {Understanding the difficulty of training deep feedforward neural networks},
  author = {Glorot, Xavier and Bengio, Yoshua},
  booktitle = {Proceedings of the thirteenth international conference on artificial intelligence and statistics},
  pages = {249--256},
  year = {2010},
  organization = {JMLR Workshop and Conference Proceedings}
}

@article{ba2016layer,
  title = {Layer normalization},
  author = {Ba, Jimmy Lei and Kiros, Jamie Ryan and Hinton, Geoffrey E},
  journal = {arXiv preprint arXiv:1607.06450},
  year = {2016}
}

@article{radford2019language,
  title = {Language models are unsupervised multitask learners},
  author = {Radford, Alec and Wu, Jeffrey and Child, Rewon and Luan, David and Amodei, Dario and Sutskever, Ilya},
  journal = {OpenAI blog},
  volume = {1},
  number = {8},
  pages = {9},
  year = {2019}
}

@misc{openwebtext,
  title = {{OpenWebText Corpus}},
  author = {Aaron Gokaslan and Vanya Cohen},
  year = {2019},
  url = {https://skylion007.github.io/OpenWebTextCorpus/}
}

@inproceedings{Baevski2018AdaptiveIR,
  title = {Adaptive Input Representations for Neural Language Modeling},
  author = {Baevski, Alexei and Auli, Michael},
  booktitle = {International Conference on Learning Representations},
  year = {2019},
  url = {https://openreview.net/forum?id=ByxZX20qFQ}
}

@inproceedings{Xiong2020OnLN,
  title = {On Layer Normalization in the Transformer Architecture},
  author = {Xiong, Ruibin and Yang, Yunchang and He, Di and Zheng, Kai and Zheng, Shuxin and Xing, Chen and Zhang, Huishuai and Lan, Yanyan and Wang, Liwei and Liu, Tie-Yan},
  booktitle = {Proceedings of the 37th International Conference on Machine Learning},
  series = {Proceedings of Machine Learning Research},
  volume = {119},
  pages = {10524--10533},
  year = {2020},
  publisher = {PMLR},
  url = {https://proceedings.mlr.press/v119/xiong20b.html}
}

@article{2021rotary,
title = {{RoFormer}: Enhanced transformer with Rotary Position Embedding},
author = {Su, Jianlin and Ahmed, Murtadha and Lu, Yu and Pan, Shengfeng and Bo, Wen and Liu, Yunfeng},
year = {2024},
publisher = {Elsevier Science Publishers B. V.},
issn = {0925-2312},
url = {https://doi.org/10.1016/j.neucom.2023.127063},
doi = {10.1016/j.neucom.2023.127063},
journal = {Neurocomput.},
}

@book{zipf1949human,
  title = {Human Behavior and the Principle of Least Effort: An Introduction to Human Ecology},
  author = {Zipf, George Kingsley},
  year = {1949},
  publisher = {Addison-Wesley Press},
  address = {Cambridge, MA}
}

\newpage
\appendix

\section{Notation}
\label{sec:notation}
We use a pre-norm causal Transformer
\citep{vaswani2017attention, radford2019language, Baevski2018AdaptiveIR, Xiong2020OnLN}
followed by a linear head that predicts absolute token position.

\paragraph{Data.}
We consider sequences of length $n$ with tokens $t_0,\dots,t_{n-1}$, where $t_0$ is always the \bos (beginning-of-sequence) token.
Let $\v{e_i} \in \R^d$ denote the token embedding at position $i$.
We study the NoPE setting: the model receives only token embeddings with no positional embeddings.

\paragraph{Model: pre-norm causal Transformer.}
We study a two-layer, pre-norm, causal Transformer.
Let $\v{h_i}^{(0)} \defeq \v{e_i}$ be the residual-stream activation at position $i$ immediately after the token embedding.
Each layer $\ell\in\{1,2\}$ applies LayerNorm \emph{before} each sublayer (attention and the multi-layer perceptron, MLP) and then adds the resulting update back
into the residual stream via a skip connection.

\paragraph{LayerNorm.}
For $\v{y}\in\R^d$, define
\begin{align}
&\LN(\v{y}) \;\defeq\; \v{g} \odot \frac{\v{y} - \mu(\v{y})}{\sqrt{\sigma^2(\v{y})+\varepsilon}} \;+\; \v{b}, \\
&\mu(\v{y}) \;=\;\frac{1}{d}\sum_{r=1}^d y_r,\qquad
\sigma^2(\v{y})\;=\;\frac{1}{d}\sum_{r=1}^d (y_r-\mu(\v{y}))^2,
\end{align}
where $\v{g},\v{b}\in\R^d$ are gain/bias parameters (learned or fixed) and $\varepsilon>0$ is a constant.

\paragraph{Layer equations (pre-norm form).}
Given the incoming residual $\v{h_i}^{(\ell-1)}$, the attention sublayer receives the normalized activations
$\v{x_i}^{(\ell)} \defeq \LN(\v{h_i}^{(\ell-1)})$ and produces an attention update $\v{o_i}^{(\ell)}$ from the causal prefix.
This update is added into the residual stream, after which the MLP sublayer again sees a normalized version of the updated residual.
Concretely, for each position $i$:
\begin{align}
\v{x_i}^{(\ell)} &\defeq \LN\!\big(\v{h_i}^{(\ell-1)}\big), \label{eq:first_layer_norm} \\
\v{o_i}^{(\ell)} &\defeq \CausalAttn^{(\ell)}\!\big(\v{x_{0:i}}^{(\ell)}\big)\in\R^d, \\
\v{\tilde h_i}^{(\ell)} &\defeq \v{h_i}^{(\ell-1)} + \v{o_i}^{(\ell)}, \\
\v{m_i}^{(\ell)} &\defeq \MLP^{(\ell)}\!\Big(\LN\!\big(\v{\tilde h_i}^{(\ell)}\big)\Big)\in\R^d, \\
\v{h_i}^{(\ell)} &\defeq \v{\tilde h_i}^{(\ell)} + \v{m_i}^{(\ell)}.
\end{align}
We denote by $\v{h_i}^{(1)}$ and $\v{h_i}^{(2)}$ the residual streams after Layers~1 and~2, respectively.
Our mechanistic analysis traces how position information propagates through these residual updates.

\paragraph{Causal self-attention.}
For a layer $\ell\in\{1,2\}$ and positions $i,j$, we assume $0\le i\le n-1$ and $0\le j\le i$.
We denote the query position as $i$ and the key/value positions as $j$.
\begin{align}
\v{q_i}^{(\ell)} &= \v{W_Q}^{(\ell)} \v{x_i}^{(\ell)} + \v{b_Q}^{(\ell)},\quad
\v{k_j}^{(\ell)} = \v{W_K}^{(\ell)} \v{x_j}^{(\ell)} + \v{b_K}^{(\ell)}, \\
\v{v_j}^{(\ell)} &= \v{W_V}^{(\ell)} \v{x_j}^{(\ell)} + \v{b_V}^{(\ell)},
\end{align}
with $\v{W_Q}^{(\ell)},\v{W_K}^{(\ell)},\v{W_V}^{(\ell)}\in\R^{d_h\times d}$ (and biases in $\R^{d_h}$).
Attention scores and weights are defined as
\begin{align}
s_{i,j}^{(\ell)} &= \frac{\big(\v{q_i}^{(\ell)}\big)^\top \v{k_j}^{(\ell)}}{\sqrt{d_h}},
\qquad
s_{i,j}^{(\ell)}=-\infty \;\;\text{for}\;\; j>i \;\; \\
\alpha_{i,j}^{(\ell)} &= \softmax_{j\le i}\!\big(s_{i,j}^{(\ell)}\big),
\qquad
\sum_{j\le i}\alpha_{i,j}^{(\ell)}=1,
\end{align}
and the attention update that is written into the residual stream is
\begin{equation}
\label{eq:attn_output}
\v{o_i}^{(\ell)} = \v{W_O}^{(\ell)} \sum_{j\le i}\alpha_{i,j}^{(\ell)} \v{v_j}^{(\ell)} + \v{b_O}^{(\ell)} \in \R^d,
\end{equation}
where $\v{W_O}^{(\ell)}\in\R^{d\times d_h}$ and $\v{b_O}^{(\ell)}\in\R^d$.
(For multi-head attention, these equations apply to each head separately and
the projected head outputs are summed. Because the weights
$\alpha_{i,j}^{(\ell,h)}$ are head-specific, one cannot in general factor the
full update through one fused OV map and one shared attention weight.)

\paragraph{Mechanism quantities.}
These quantities belong to the second attention layer, unless a superscript $(1)$ marks the first.
The BOS input is $\v{BOS}$, and in the ideal construction every later token has the same input $\v{u}$.
A prime denotes a vector after $\BOV=\v{W_O}\v{W_V}$, so $\v{x'_j}=\BOV\v{x_j}$, and $\wBOS{2}$ and $\v{u'}$ are the values of BOS and of the later tokens.
The BOS projection of an input $\v{x_j}$ is $\langle\v{x_j},\v{BOS}\rangle/\|\v{BOS}\|^2$, and \Cref{app:denoise_centering} defines its centered version.
The value projection of token $j$ is $\langle\v{x'_j},\wBOS{2}\rangle/\|\wBOS{2}\|$, and its level for the later tokens is $\langle\v{u'},\wBOS{2}\rangle/\|\wBOS{2}\|$.
The projection of the attention update is $\langle\v{o_i},\wBOS{2}\rangle/\|\wBOS{2}\|$, where $\v{o_i}$ is taken without the constant bias $\v{b}_{\mathrm{attn}}$.
In trained models, the first $a$ tokens keep a high BOS projection, the later tokens are the tokens at positions $j\ge a$, and $\denoisesalientattn{i}$ is the attention on the first $a$ tokens.

\section{Proofs}
\label{app:proofs}

This appendix proves that Xavier initialization makes Layer-1 attention near-uniform, and proves \Cref{lem:layer1_snr}.

\subsection{Standard Xavier initialization makes Layer-1 attention near-uniform}
\label{app:xavier_uniform_attention}

Under standard Xavier initialization, the components of
$\v{q_i}^{(1)}$ and $\v{k_j}^{(1)}$ are centered and have variance $\Theta(1)$.
Each product $q_{i,r}^{(1)}k_{j,r}^{(1)}$ is therefore centered with
variance $\Theta(1)$. Independence across dimensions gives
\[
\E\!\left[\left\langle \v{q_i}^{(1)},\v{k_j}^{(1)}\right\rangle\right]=0.
\]
The zero mean makes the second moment equal to the variance:
\[
\E\!\left[\left\langle \v{q_i}^{(1)},\v{k_j}^{(1)}\right\rangle^2\right]
=
\Var\!\left[\left\langle \v{q_i}^{(1)},\v{k_j}^{(1)}\right\rangle\right]
=
\sum_{r=1}^{d}\Var\!\left[q_{i,r}^{(1)}k_{j,r}^{(1)}\right]
=
\Theta(d).
\]
The root-mean-square magnitude is therefore $\Theta(\sqrt d)$. Thus,
\[
\left\langle \v{q_i}^{(1)},\v{k_j}^{(1)}\right\rangle
=
O(\sqrt d),
\qquad
\|\v{q_i}^{(1)}\|,\|\v{k_j}^{(1)}\|=\Theta(\sqrt d).
\]
Their cosine is $O(1/\sqrt d)$, so the vectors are approximately orthogonal.
Attention divides this dot product by $\sqrt d$, giving
\[
s_{i,j}^{(1)}
=
\frac{\left\langle \v{q_i}^{(1)},\v{k_j}^{(1)}\right\rangle}{\sqrt d}
=
O(1).
\]

Thus, $\exp(s_{i,j}^{(1)})=\Theta(1)$ for every typical key. Summing over
the causal prefix gives
\[
\sum_{k=0}^{i}\exp(s_{i,k}^{(1)})
=
\Theta(i+1).
\]
Each attention weight therefore has the uniform scale
\[
\alpha_{i,j}^{(1)}
=
\frac{\exp(s_{i,j}^{(1)})}
{\sum_{k=0}^{i}\exp(s_{i,k}^{(1)})}
=
\Theta\!\left(\frac{1}{i+1}\right).
\]
Layer~1 attention thus forms a diffuse average over the causal prefix.
The trained models retain this pattern
(\Cref{fig:attn_maps_1h}).

\subsection{Proof of the Layer-1 \bos-signal lemma}
\label{app:proof_layer1_anchor}

\begin{proof}[Proof of \Cref{lem:layer1_snr}]
Under the prefix-average approximation in
\Cref{eq:denoise_prefix_average}, the \bos projection is
\begin{align}
\left\langle \LN(\v{\tilde h_i}),\xBOS{1}\right\rangle
&\approx
\left\langle
\frac{1}{\sqrt{i+1}}\sum_{j=0}^{i}\v{x'_j},
\xBOS{1}
\right\rangle \\
&=
\frac{\|\xBOS{1}\|^2}{\sqrt{i+1}}
+
\frac{1}{\sqrt{i+1}}
\left\langle
\sum_{j=1}^{i}\v{x'_j},\xBOS{1}
\right\rangle.
\end{align}
The assumed random-vector bound makes the second term
\[
\frac{\Theta(\sqrt{id})}{\sqrt{i+1}}=\Theta(\sqrt d).
\]
Since $\|\xBOS{1}\|^2=\Theta(d)$, the first term is
$\Theta(d/\sqrt{i})$. Dividing the two scales gives
$\Theta(\sqrt{d/i})$.
\end{proof}

\crefalias{section}{appendix}

\section{Additional Experimental Details}
\label{app:details}

\paragraph{Training.}
The position models train all parameters to predict the position of every token through a linear head.
They use AdamW with cosine decay for 20{,}000 iterations at $L=1024$, with batch size~32 and gradient accumulation~4.
\modelone uses learning rate $3\times10^{-4}$, because at $6\times10^{-4}$ its single 768-dimensional head becomes unstable near the peak of the schedule.
We use the checkpoints with the best validation loss, at iteration 19{,}500 for \modelone and 17{,}500 for \modelfull.
The $L=8192$ variant uses batch size~4 with gradient accumulation~4.

\lmbos has six layers, twelve heads per layer, and $d=768$.
It trains on OpenWebText next-token prediction for 20{,}000 iterations at $L=1024$, with \bos prepended to every sequence.
It uses AdamW, learning rate $3\times10^{-4}$, batch size~32, and gradient accumulation~4, so each iteration processes 128 sequences.
Training uses bfloat16, zero dropout, no biases, and LayerNorm before both attention and the MLP.
We evaluate the final checkpoint, and we do not select it by probe fit.

\paragraph{Data and splits.}
All evaluations use held-out OpenWebText validation text, tokenized with the GPT-2 tokenizer, with \bos, the end-of-text token, at position~0.
We draw sequence start offsets from a non-overlapping grid, so the reference (640 sequences), probe-fitting (320), and evaluation (1{,}600) splits share no tokens.
At $L=8192$ the validation set supports only 541 non-overlapping sequences, and the splits reduce to 128, 64, and 340.

\paragraph{Reporting.}
Forward passes run in fp32, and diagnostic accumulations run in fp64.
With no edit, our recomputation of the forward pass reproduces the predictions and the loss of each model exactly.
We generate every numeric table from saved predictions and experiment summaries.

\subsection{The Layer-1 projection in single sequences of \modelone}

\begin{figure}[t]
\centering
\includegraphics[width=0.65\linewidth]{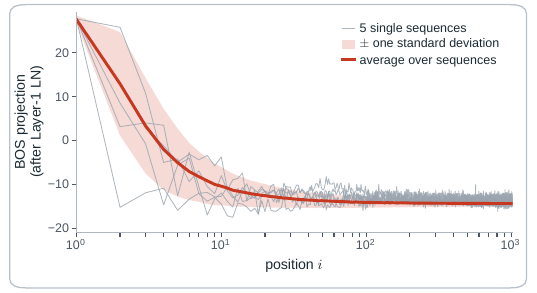}
\caption{\textbf{The Layer-1 \bos projection averaged over sequences falls with position, but single sequences are noisy around it.}
The BOS projection in \modelone after the first attention layer, on a log position axis.
It shows five single sequences and the average over the evaluation sequences, with a band of one standard deviation.}
\label{fig:app_step1_sequences}
\end{figure}

\paragraph{Single sequences do not order positions at Layer~1.}
\Cref{fig:app_step1_sequences} compares the \modelone projection averaged over sequences with single sequences.
After the first positions, each sequence fluctuates around this average by more than the average changes.
The average has Spearman correlation $-0.938$ with position.
For single sequences, the correlation is negative in 67.1\% of sequences, and its interquartile range is $-0.398$ to $0.084$.

\subsection{Attention maps of \modelone}
\label{app:attn_maps_1h}

\begin{figure}[h]
\centering
\includegraphics[width=\linewidth]{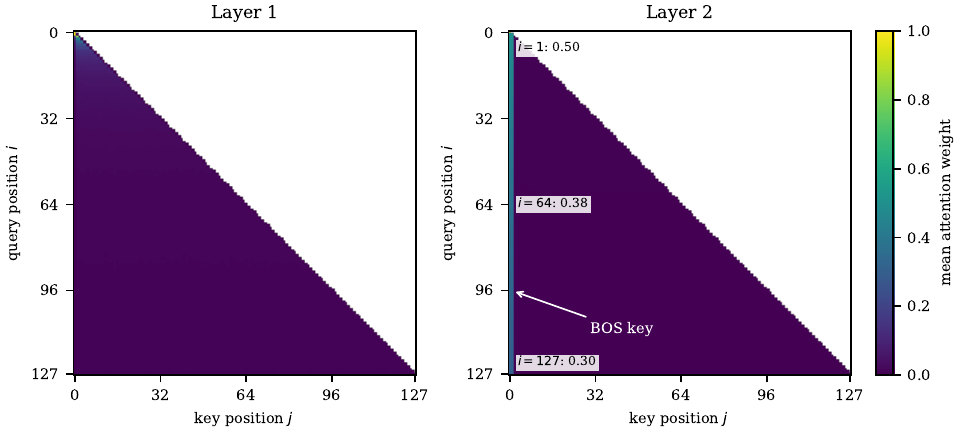}
\caption[1H attention maps]{\textbf{Layer~1 of \modelone averages its prefix, and Layer~2 puts a decaying weight on \bos.}
Each map shows the attention averaged over the evaluation sequences, for the first 128 positions.
The Layer-1 weights fall row by row as the prefix grows, as a near-uniform average does.
In Layer~2, the \bos column stands out, and its weight falls from 0.50 at $i=1$ to 0.30 at $i=127$, as the mechanism's formula predicts.}
\label{fig:attn_maps_1h}
\end{figure}

\paragraph{Layer 1 is near-uniform and Layer 2 moves its weight onto \bos.}
\Cref{fig:attn_maps_1h} shows the two attention maps of \modelone, the single-head model in \Cref{sec:denoise_evidence}.
Layer-1 attention spreads over the causal prefix without a preferred key, which is the premise Step 1 needs for the prefix average.
Layer-2 attention concentrates on \bos, which is the condition Step 3 needs for the \bos weight to act as the positional scalar.

\newcommand{\denoisegap}{G}
\newcommand{\denoisecontent}[1]{q_{#1}}
\newcommand{\denoisemeancontent}[1]{\bar q_{#1}}
\section{BOS Separation}
\label{app:denoise_derivation}

The common BOS projection of the later tokens need not be zero to support a BOS-attention readout.
We derive the exact projection and remainder terms.
All formulas concern one head, with the constant attention bias separated as in \Cref{eq:denoise_attention}.

\subsection{Centering keeps the shared BOS component in the reference mean}
\label{app:denoise_centering}

Let $\boldsymbol{\mu}$ be the reference mean of the normalized second-layer inputs over all tokens after BOS, and set $\dBOS{2}=\xBOS{2}-\boldsymbol{\mu}\ne0$.
This mean includes any BOS component that its inputs share.
We decompose each input exactly,
\begin{equation}
\begin{aligned}
\v{x_j}&=\boldsymbol{\mu}+\denoisecenteredshare{j}\dBOS{2}+\denoiseremainder{j},\\
\denoisecenteredshare{j}&\defeq\frac{\langle \v{x_j}-\boldsymbol{\mu},\dBOS{2}\rangle}{\|\dBOS{2}\|^2},
\qquad \langle\denoiseremainder{j},\dBOS{2}\rangle=0.
\end{aligned}
\label{eq:share_two_level}
\end{equation}
Here $\denoisecenteredshare{j}$ is the centered BOS projection, with $\denoisecenteredshare{0}=1$ and $\denoiseremainder{0}=\v{0}$.
It can be negative or larger than one.
A zero centered projection does not imply a zero BOS projection.

The mean centered projection of the tokens after BOS is zero on the reference split.
This does not require each projection to vanish.
Early tokens with a high projection can balance later tokens with a negative one.
The value map sends the mean to $\boldsymbol{\mu}'=\BOV\boldsymbol{\mu}$, which retains its shared BOS component.
In the ideal construction, $\boldsymbol{\mu}'=\v{u'}$.
Thus, $\BOV\dBOS{2}=\wBOS{2}-\boldsymbol{\mu}'$.

\section{Empirical Protocol and Additional Diagnostics}
\label{app:denoise_empirical_details}

\subsection{Models, splits, and curve definitions}
We study three NoPE settings trained on OpenWebText with \bos at position~0 and context length $L=1024$.
\modelone and \modelfull have two layers, $d=768$, and respectively one and twelve heads per layer.
Both train all parameters to predict position.
\lmbos has six layers, twelve heads per layer, and $d=768$.
It trains only for next-token prediction, and we evaluate its final checkpoint at iteration 20{,}000.
\Cref{app:details} gives the training details.

We use one illustrative model per setting and keep it fixed across measurements and interventions.
For multi-head models, we select second-layer heads whose reference BOS weight exceeds ten times the mean weight per token after BOS.
The largest reference ratio selects the illustrated LM head.
Selection does not use evaluation fits or intervention losses.
\modelone has two BOS-salient positions, while the LM comparison uses BOS alone.

Reference sequences determine directions and head selection, separately from the probe and evaluation sequences.
Every measurement, figure, probe, and intervention uses the same 1{,}600 evaluation sequences.
Every probe fits on the 320 separate sequences.

We report mean absolute error (MAE) in tokens over all positions, \bos included.
LM loss averages next-token cross-entropy over queries~0 through~1022.
Shaded bands show within-position standard deviations across sequences.
Calibrated predictors use mean-squared-error $R^2$, while the position-model reconstruction uses explained variance.

We measure the BOS projection as $\langle\v{x_j},\b\rangle/\|\b\|^2$.
The matched comparison applies the second layer's learned LayerNorm to both residual activations, with each stage's BOS input as its reference.
The second column of \Cref{fig:step_evidence} uses this matched comparison at every position.

The LM inputs have two approximate BOS projection levels, and the level of the later tokens is not zero.
Across all later tokens, the post-MLP mean is 0.903.
Averaged over sequences, the BOS projections of different later positions differ by at most 0.023.
At a single position, the standard deviation across sequences is 0.022 on average.
Position~1 has mean BOS projection 0.923, compared with 0.901 at position~1023.
Before the MLP, the same positions have mean BOS projection 0.352, differ by up to 0.183, and have standard deviation 0.074 at a single position.
BOS stays at one by definition.
These measurements describe scalar BOS projections.
Other components of the inputs and mapped values can vary across tokens.

We calculate the plotted readout separately for each evaluation sequence.
Recall that $\langle\v{x'_j},\wBOS{2}\rangle/\|\wBOS{2}\|$ is the value projection of token $j$.
Let $\denoisefigurelevel$ be its mean over the evaluation sequences and the keys after the BOS-salient positions, $j\ge2$ for \modelone and $j\ge1$ for the LM.
The dashed Step~5 curve uses
\[
\denoisefigureinverse{i}=
\frac{\langle\v{o_i},\wBOS{2}\rangle/\|\wBOS{2}\|-\denoisefigurelevel}
{\|\wBOS{2}\|-\denoisefigurelevel},
\qquad
\langle\v{o_i},\wBOS{2}\rangle=\sum_{j=0}^{i}\alpha_{i,j}\langle\v{x'_j},\wBOS{2}\rangle.
\]

The solid curve shows attention on positions~0 and~1 for \modelone, and BOS alone for the LM.
We plot each quantity's mean and standard deviation across sequences.
These curves use an evaluation-mean level, so they are descriptive rather than held-out predictor tests.

\subsection{\modelfull Follows the Five Steps}
\label{app:denoise_position_steps}

We repeat the measurements of \Cref{subsec:measurements} in \modelfull, for the six heads whose reference \bos weight is more than ten times the mean weight per token after BOS.

\paragraph{Step 1: The first attention layer adds a noisy BOS direction correlated with position.}
We measure the BOS projection of $\LN(\v{\tilde h_i})$ as in \modelone.
Averaged over sequences, this projection orders positions with Spearman correlation $0.956$.
Single sequences are noisy around the average, with a median correlation of only $0.304$.
A nonlinear probe on the projection reaches $R^2=0.161$ and MAE 229.6 tokens.

\paragraph{Step 2: The first MLP separates BOS from later tokens.}
At the later tokens $j\ge2$, the mean BOS projection moves from $-0.792$ to $-0.189$.
Averaged over sequences, the BOS projections of different later positions differ by up to 1.020 before the MLP and by at most 0.210 after it.
At a single position, the standard deviation across sequences falls from 0.031 to 0.007 on average.
Position~1 keeps a BOS projection of 0.962, so \modelfull also has $a=2$ BOS-salient positions.

\paragraph{Step 3: The second attention layer encodes position in BOS attention weights.}
We measure how well the attention weights $\abos$ match the mechanism's formula, here $k/(2k+i-1)$.
We fit $k$ for each head on 320 sequences outside the evaluation set.
Across the six heads, $\log k$ ranges from 4.09 to 4.67, and the formula explains the weights with $R^2$ from 0.996 to 0.998.

\paragraph{Step 4: The attention output interpolates between two fixed levels.}
We measure how well the second-layer values form two fixed levels on $\wBOS{2}$.
In all six heads, the \bos value and the later values point in opposite directions, with median cosine from $-1.000$ to $-0.998$.
In head~5, which has the largest ratio, 40.7, the levels are $\|\wBOS{2}\|=325.1$ and $\langle\v{u'},\wBOS{2}\rangle/\|\wBOS{2}\|=-79.2$, a gap of 404.3.
Across the heads, projections at positions $\ge2$ vary with standard deviation 1.2\% to 1.6\% of the gap.

\paragraph{Step 5: The projection of the attention output carries position.}
We predict $\langle\v{o_i},\wBOS{2}\rangle$ from each sequence's measured attention weights $\denoisesalientattn{i}$ and the two levels of Step~4.
The prediction explains it with $R^2$ from 0.961 to 0.976 across the heads.
In every head, the projection orders positions with Spearman correlation at most $-0.989$ in each of the 1600 sequences.
A nonlinear probe on the projection of one head reaches $R^2=0.997$ and MAE 5.0 tokens.

\subsection{Shared-input intervention protocol}
We test whether the trained readouts depend on the measured components.
For second-layer edits, we estimate the mean $\boldsymbol{\mu}$ of the tokens after BOS from the reference split.
We change the centered BOS projection in key or value inputs without changing queries.
These shared-input edits affect all second-layer heads.

Each random control applies the corresponding operation along a random direction with the same norm as the target direction.
The resulting perturbation magnitudes can differ.
The position models retain their trained readouts, and the LM uses a probe fitted on clean second-layer post-MLP residual activations.
No readout is refit after an intervention.
These tests measure the accuracy of the original readout after each edit.
A newly fitted probe could recover additional position information.

\paragraph{Value-projection edits change one projection of each selected head.}
Each edit uses the value projections $\langle\v{x'_j},\wBOS{2}\rangle/\|\wBOS{2}\|$ of a selected head, as defined above.
We estimate the later level $\langle\v{u'},\wBOS{2}\rangle/\|\wBOS{2}\|$ as their mean over reference keys $j\ge a$.
Each edit replaces some of these projections by new values and adds the resulting change of $\langle\v{o_i},\wBOS{2}\rangle/\|\wBOS{2}\|$ along $\wBOS{2}$.
Every other direction of the attention update stays unchanged, and attention weights stay at their measured values.
The common-projection edit sets the value projection to the later level for $j\ge a$, and the equal-projection edit does so for $j<a$.
The readout removal sets every value projection to zero.

\subsection{Supporting comparisons}
\label{app:supporting_comparisons}

\paragraph{The second layer makes position precise.}
We compare \modelone with one-layer models that share its width, context length, optimizer, learning rate, and 20{,}000 training steps.
The one-layer model has a single attention layer and MLP before the position head.
It reaches $R^2$ of 0.972 and 0.971 in two training runs, with MAE about 30 tokens (\Cref{tab:depth_comparison}).
The two-layer models reach 0.998 and 0.999, with MAE 2.3 and 2.6 tokens.
The pairs are not matched in training precision, which is float16 or bfloat16.
The precision assignment is reversed between the two runs, and the gap has the same size in both, so precision does not explain it.

\begin{table}[H]
\centering
\small
\caption{\textbf{A second layer reduces position error about tenfold.}
Each row pairs a one-layer and a two-layer position model with the same random seed.
We report $R^2$ and MAE in tokens of the trained position head over positions 0 to 1023.}
\label{tab:depth_comparison}
\begin{tabular}{@{}l rr rr@{}}
\toprule
 & \multicolumn{2}{c}{one layer} & \multicolumn{2}{c}{two layers} \\
\cmidrule(lr){2-3}\cmidrule(lr){4-5}
Training run & $R^2$ & MAE & $R^2$ & MAE \\
\midrule
run 1 & 0.972 & 30.3 & 0.998 & 2.3 \\
run 2 & 0.971 & 28.9 & 0.999 & 2.6 \\
\bottomrule
\end{tabular}

\end{table}

\paragraph{The \bos-weight readout holds from $L=1{,}024$ to $L=32{,}768$.}
\Cref{tab:length_readouts} reports training and evaluation of \modelone at each context length.
These tests measure position readouts within the training length.
The \bos weight averaged over sequences falls monotonically with position at every length.
A nonlinear probe fitted on the \bos attention weight alone reaches $R^2$ of at least 0.999.
A linear probe on the same weight reaches only 0.735 to 0.805, because the mechanism encodes position nonlinearly in this weight.
The longer runs use fewer sequences per training step, with the same learning rate and number of steps.

\begin{table}[H]
\centering
\small
\caption{\textbf{The \bos attention weight carries position at every tested context length.}
Each model trains and is evaluated at length $L$, and we report $R^2$ over positions 0 to $L-1$.
The Spearman column correlates the \bos weight averaged over sequences with position.
Probes on $\alpha$ fit on the separate sequences and use the \bos weight of the second-layer head.}
\label{tab:length_readouts}
\setlength{\tabcolsep}{4pt}
\begin{tabular}{@{}l r r rrr@{}}
\toprule
 & & \bos weight & \multicolumn{3}{c}{$R^2$} \\
\cmidrule(lr){4-6}
$L$ & Sequences & Spearman & trained head & MLP on $\alpha$ & linear on $\alpha$ \\
\midrule
1{,}024 & 1{,}600 & $-$1.000 & 0.998 & 0.999 & 0.772 \\
8{,}192 & 340 & $-$1.000 & 0.997 & 0.999 & 0.805 \\
32{,}768 & 80 & $-$1.000 & 1.000 & 1.000 & 0.735 \\
\bottomrule
\end{tabular}

\end{table}

\FloatBarrier

\newcommand{\stepbosdir}{\v{e}_{\mathrm{BOS}}}
\newcommand{\stepbefore}[1]{p_{#1}}
\newcommand{\stepscale}[1]{\lambda_{#1}}
\newcommand{\stepafter}[1]{p_{#1}^{\mathrm{LN}}}
\newcommand{\stepratiovar}{r}
\newcommand{\stepratio}[1]{\stepratiovar_{#1}}
\newcommand{\stepcurve}{g}

\section{Optional Step 6: LayerNorm Makes the BOS Readout Nearly Linear}
\label{app:step6}

The following LayerNorm makes the BOS projection nearly linear in position.
Before LayerNorm, Step~5 gives a projection that is affine in $\abos=k/(k+i)$, so equal position steps produce unequal projection changes.
After the following LayerNorm, and with $\v{q}\perp\b'$ and $\v{u'}=0$, the projection on $\b'$ is $\frac{\sqrt d\,\|\b'\|}{\sqrt{\|\b'\|^2+c^2\|\v{q}\|^2(1+i/k)^2}}$, with the form $A/\sqrt{B+Ci+Di^2}$.
For example, with the learned \modelone value $k=197$ and $c\|\v{q}\|/\|\b'\|=0.21$, the constants are $A=27.1$, $B=1$, $C=4.3\times10^{-4}$, and $D=1.1\times10^{-6}$.
With these constants, the post-LayerNorm projected values in the desired range ($i$ from 1 to 1023) are approximately linear.

To analyze this approximate linearity, we can view the projection above as a composition of two functions, $r(i)$ and $g(r)$, given below, scaled by a constant $\sqrt{d}$:
\begin{equation}
\stepafter{i}\defeq\frac{\dot{\LN(\v{\tilde h_i}^{(2)})}{\b'}}{\|\b'\|}
=\frac{\sqrt d\,\|\b'\|}{\sqrt{\|\b'\|^2+c^2\|\v{q}\|^2(1+i/k)^2}}
=\sqrt d\,\stepcurve(r(i)),
\label{eq:step6_readout}
\end{equation}
where
\begin{equation}
r(i)\defeq\frac{c\|\v{q}\|}{\|\b'\|}\Big(1+\frac{i}{k}\Big),
\qquad
\stepcurve(\stepratiovar)\defeq\frac{1}{\sqrt{1+\stepratiovar^2}}.
\label{eq:step6_ratio}
\end{equation}
The function $r(i)$ is linear in $i$, while $g$ is near linear where the $r$ function takes its values.
For positions $i$ from 1 to 1023, $r(i)$ takes values from 0.21 to 1.30.
On this range, $g(r)$ is fitted by a line with $R^2=0.999$.
The function $\stepcurve$ is closest to a line near its inflection point $\stepratiovar=1/\sqrt2$, and this range contains that point.

\begin{figure}[htbp]
\centering
\includegraphics[width=\linewidth]{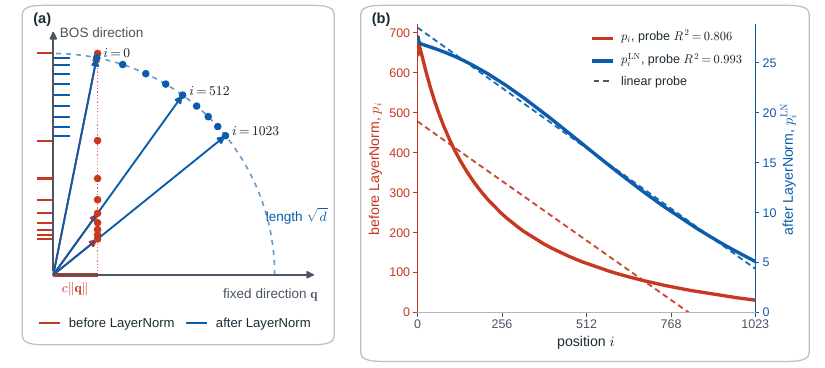}
\caption{\textbf{LayerNorm turns the shrinking BOS projection into a nearly linear readout.}
(a)~In the construction with $k\approx197$, red and blue vectors show the input before and after LayerNorm at positions $0,128,\dots,896,1023$.
Blue vectors have length $\sqrt d$, and BOS-axis ticks mark the projections.
(b)~In the trained \modelone model, the medians of the projections before LayerNorm, $\stepbefore{i}=\langle\v{\tilde h_i}^{(2)},\b'\rangle/\|\b'\|$ (left axis), and after it, $\stepafter{i}$ (right axis), over 1{,}600 evaluation sequences, with dashed linear probes.}
\label{fig:step6_geometry}
\end{figure}

In the trained \modelone, $\v{u'}$ is not 0 but antiparallel to $\b'$, with median cosine $-0.996$ (\Cref{sec:denoise_evidence}).
Thus, $\v{u'}=-\eta\b'$, and the projection is the same fraction with $\|\b'\|$ replaced by $(1-\eta i/k)\|\b'\|$.
For the measured $\eta=0.226$, with the same $k$ and ratio, a line still fits this projection with $R^2=0.990$.
This explains why the measured projection in \modelone becomes nearly linear, with $R^2$ rising from 0.806 before LayerNorm to 0.993 after it (\Cref{fig:step6_geometry}b).

\newpage

\end{document}